\documentclass[journal,twoside,web]{ieeecolor}
\usepackage{generic}
\usepackage{cite}
\usepackage{amsmath,amssymb,amsfonts}
\usepackage{algorithmic}
\usepackage{graphicx}
\usepackage{algorithm,algorithmic}
\usepackage{hyperref}
\usepackage{textcomp}

\usepackage{framed,multirow}

\usepackage{subcaption}
\usepackage{booktabs}
\let\labelindent\relax
\usepackage{enumitem}
\def\BibTeX{{\rm B\kern-.05em{\sc i\kern-.025em b}\kern-.08emT\kern-.1667em\lower.7ex\hbox{E}\kern-.125emX}}
\begin{document}
\title{TKRL: Targeted Knowledge Rectification Learning against Teacher-Originated Defects in Domain Continual Segmentation}

\author{Zhanshi Zhu, Wenjian Gu, Xiangyu Li, Qince Li, Yongfeng Yuan, Wei Wang, \IEEEmembership{Member, IEEE}, Kuanquan Wang, \IEEEmembership{Senior Member, IEEE}, Suyu Dong, Shuo Li, \IEEEmembership{Senior Member, IEEE}%
	\thanks{This work was supported in part by the National Natural Science Foundation of China under Grants 62272135, 62372135, 62133009, and 62202092; in part by the Key Research and Development Program of Heilongjiang Province under Grant 2023X01A08; in part by the Postdoctoral Fellowship Program of CPSF under Grant GZC20242214; and in part by the China Postdoctoral Science Foundation under Grant 2024M754207. (Corresponding authors: Xiangyu Li; Wei Wang; Suyu Dong.)
	}
	\thanks{Zhanshi Zhu, Wenjian Gu, Xiangyu Li, Qince Li, Yongfeng Yuan, and Kuanquan Wang are with the Faculty of Computing, Harbin Institute of Technology, Harbin, China (e-mail: zhu\_zhanshi@stu.hit.edu.cn; 221b903106@stu.hit.edu.cn; lixiangyu@hit.edu.cn; qinceli@hit.edu.cn; yongfeng.yuan@hit.edu.cn; wangkq@hit.edu.cn). Wei Wang is with the Faculty of Computing, Harbin Institute of Technology, Shenzhen, China (e-mail: wangwei2019@hit.edu.cn). Suyu Dong is with the College of Computer and Control Engineering, Northeast Forestry University, Harbin, China (e-mail: dongsuyu@nefu.edu.cn). Shuo Li is with the Department of Biomedical Engineering, and Computer and Data Science, Case Western Reserve University, OH, USA (e-mail: shuo.li11@case.edu).}%
}

\maketitle

\begin{abstract}

Knowledge distillation can mitigate catastrophic forgetting in domain continual segmentation by transferring knowledge from the older model to the newer model. However, existing distillation‐based methods primarily emphasize knowledge retention while overlooking inherent defects in the older teacher models. As a result, these teacher-originated defects, such as knowledge gaps or biases, are propagated and exacerbate forgetting.
To address this challenge, we propose a Targeted Knowledge Rectification Learning framework (TKRL) to probe and correct teacher-originated defects. TKRL consists of two modules:
(1) Probe‐augmented Class Distillation, which generates gradient‐driven "probes" to uncover underrepresented features in the older model, thereby bridging knowledge gaps by distilling hidden information into the new model;
(2) Variance‐guided Masked Autoencoder, which selectively masks and reconstructs critical high‐uncertainty patches across multi‐level semantic regions, thereby correcting biases inherited from the older model.
Our experimental results show that TKRL effectively rectifies knowledge gaps and biases, thereby mitigating catastrophic forgetting and enhancing performance in domain continual segmentation.
The implementation code is publicly available at: \url{https://github.com/PerceptionComputingLab/TKRL_DCMIS}.

\end{abstract}


\section{Introduction}
\begin{figure*}[t]
	\centering
	\includegraphics[width=\textwidth]{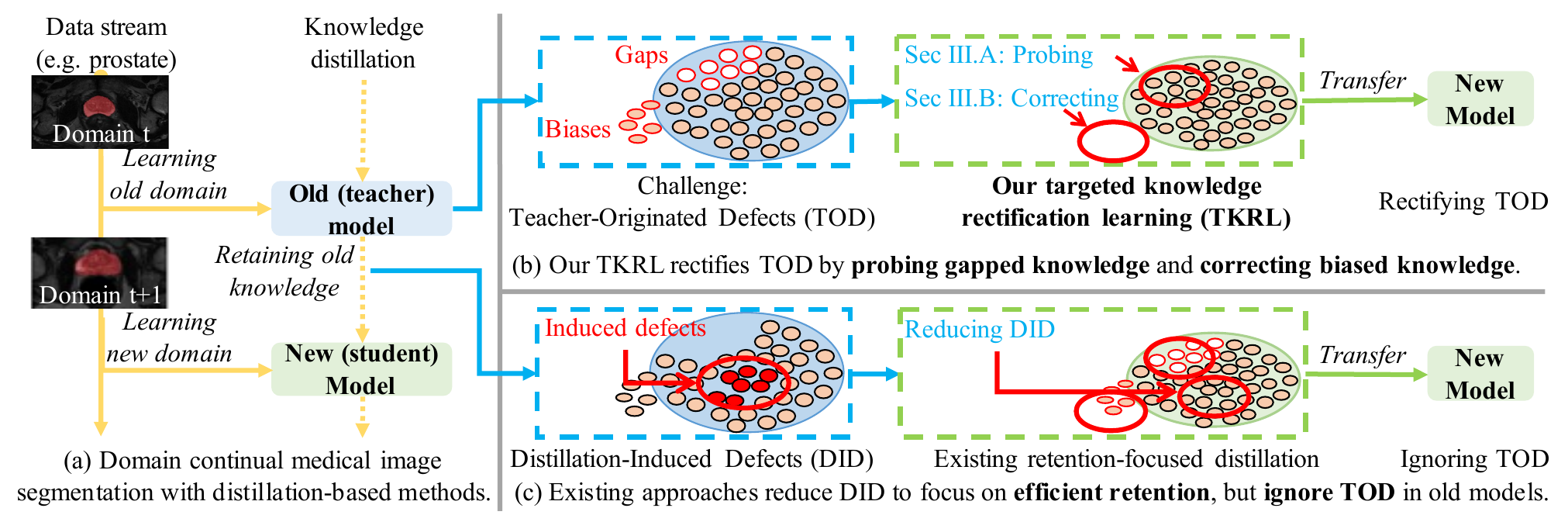} 
	\caption{
		(a) Domain continual medical image segmentation enables a segmentation model to adapt sequentially to new domains while preserving previously learned knowledge.%
		(b) TOD is an often‐overlooked challenge arising from defective older models, characterized by knowledge gaps or biases. Our proposed TKRL addresses TOD by probing such gaps and correcting inherited biases, thus preventing error accumulation.%
		(c) Existing distillation‐based approaches focus on efficiently retaining knowledge by reducing DID. However, this reduction ignores TOD, resulting in error propagation and further exacerbating forgetting.
	} 
	\label{limitations}
\end{figure*}

Domain continual medical image segmentation aims to adapt models to new domains while preserving knowledge acquired from previous ones \cite{zhu2024boosting}, as illustrated in Fig.~\ref{limitations}(a). This capability is vital in medical scenarios, where segmentation models continually integrate new data sources yet must sustain accurate performance on previously learned domains \cite{gonzalez2020wrong}. A primary challenge in this setting is catastrophic forgetting, in which newly learned knowledge degrades the model’s segmentation accuracy on earlier domains \cite{perkonigg2021dynamic}. To mitigate catastrophic forgetting, knowledge distillation has proven an effective strategy: transferring learned representations from an older (teacher) model to a newer (student) model when new data become available \cite{li2017learning,hinton2015distilling}.

However, existing distillation‐based methods typically assume that the teacher (older) model provides accurate and comprehensive knowledge. This assumption neglects an essential yet overlooked challenge, which we term \textit{Teacher‐Originated Defects} (TOD; Fig.~\ref{limitations}(b)). Unlike distillation‐induced defects (DID; Fig.~\ref{limitations}(c)), which result directly from knowledge‐transfer procedures, TOD originate inherently within the older teacher model itself. Specifically, in medical image segmentation tasks, the teacher model may suffer from incomplete knowledge or biased representations due to limitations such as small‐scale training datasets, imprecise annotations, and restricted model capacity \cite{shamshad2023transformers}. As a result, these embedded gaps or biases can propagate through subsequent distillation stages, amplifying errors and exacerbating catastrophic forgetting in segmentation models.

\begin{figure*}[t]
	\centering
	\includegraphics[width=\textwidth]{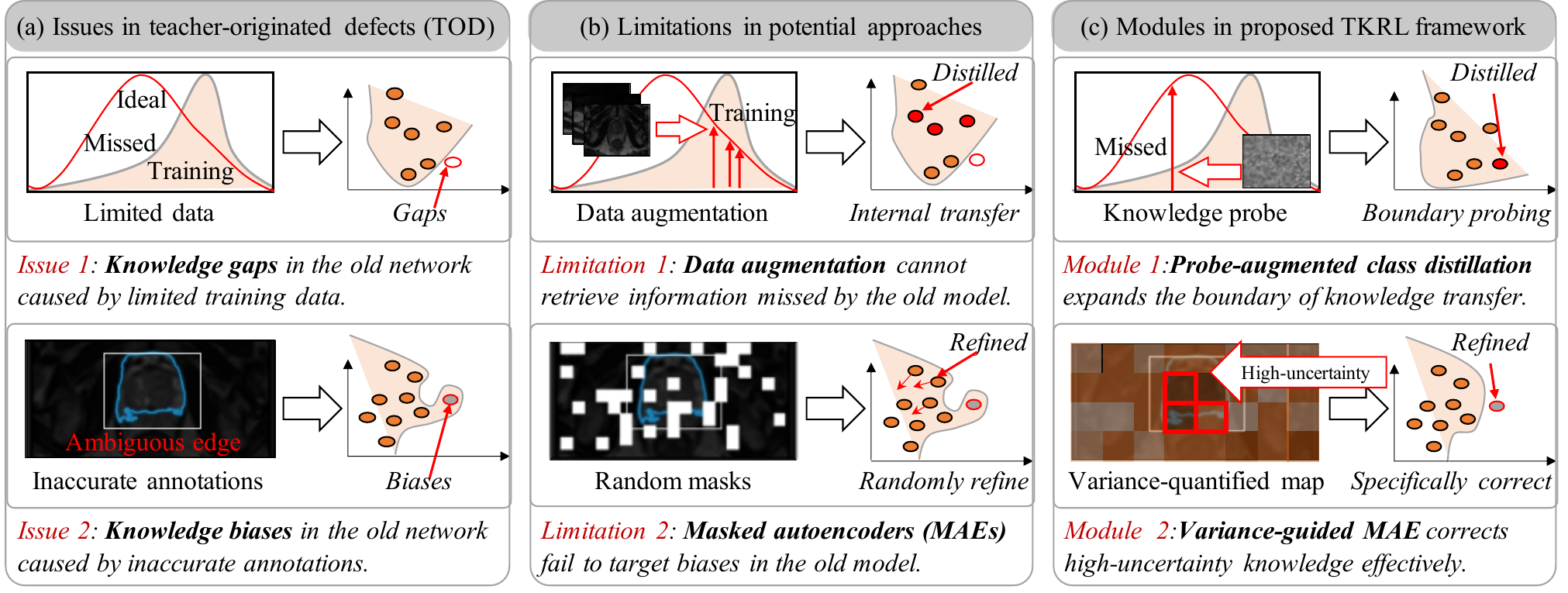} 
	\caption{
		Existing approaches have limitations in addressing knowledge gaps and biases in domain continual medical image segmentation. Our TKRL addresses them by Probe‐augmented Class Distillation and Variance‐guided Masked Autoencoder.%
	} 
	\label{contributions}
\end{figure*}

Specifically, within distillation‐based frameworks, teacher‐originated defects primarily manifest as two critical issues (Fig.~\ref{contributions}(a)): Knowledge Gaps and Knowledge Biases. First, \textbf{Knowledge Gaps} arise due to the limited scale and high anatomical complexity of medical imaging datasets \cite{mall2023comprehensive}. Models trained under such conditions may fail to fully capture essential anatomical patterns or subtle domain‐specific nuances, resulting in incomplete feature representations. Because knowledge distillation can only transfer the knowledge already acquired by the teacher model, these existing gaps persist and may even compound over successive distillation stages, progressively undermining the model’s ability to retain previously learned competencies. Second, \textbf{Knowledge Biases} stem from inherent annotation inaccuracies or inconsistencies frequently encountered in medical image datasets, including ambiguous organ boundaries, overlapping anatomical structures, and inter‐annotator variability \cite{li2023curriculum}. Older models inevitably absorb these annotation‐induced biases, and through distillation processes, propagate them into subsequent models, thereby causing persistent degradation of segmentation performance over time.

Although data augmentation (DA) and masked autoencoders (MAEs) have demonstrated potential in related contexts \cite{zhu2021class,liu2024continual,zhai2023masked}, they exhibit notable limitations in addressing teacher‐originated defects (Fig.~\ref{contributions}(b)). 
On one hand, knowledge distillation using DA cannot recover information that the older model initially failed to capture, because DA primarily enhances robustness by introducing transformations within the existing data distribution \cite{garcea2023data}. Consequently, DA cannot fundamentally introduce novel patterns or underrepresented knowledge absent from the original training set, leaving knowledge gaps unresolved. On the other hand, MAE‐based distillation methods lack targeted mechanisms to effectively mitigate biases inherited from the older model. Although MAEs improve generalization by randomly masking and reconstructing image patches \cite{he2022masked}, their randomness may bypass crucial regions such as high‐uncertainty semantic boundaries, preventing targeted correction of specific biases.

\begingroup
\renewcommand{\thefootnote}{}
\footnotetext{
	\copyright~2026 The Authors.
	This work is licensed under a Creative Commons 
	Attribution 4.0 License. For more information, see
	\url{https://creativecommons.org/licenses/by/4.0/}.
	
	The final published version is available at
	\url{https://doi.org/10.1109/JBHI.2026.3656447}.
}
\endgroup

To overcome these critical limitations, we propose a novel framework named \textbf{Targeted Knowledge Rectification Learning (TKRL)}, specifically designed to rectify teacher‐originated defects in domain continual medical image segmentation (Fig.~\ref{limitations}(b)). TKRL overcomes the limitations of DA and MAEs by probing gaps and correcting biases without altering the original model’s valuable knowledge. TKRL comprises two innovative modules (Fig.~\ref{contributions}(c)):  
(1) \textbf{Probe‐augmented Class Distillation (PCD)}, which generates gradient‐driven probes to actively uncover and transfer previously unexplored knowledge regions from the older model, thereby effectively bridging knowledge gaps; and  
(2) \textbf{Variance‐guided Masked Autoencoder (VMA)}, which identifies and masks high‐uncertainty semantic regions based on variance measured across multi‐scale feature representations, and selectively reconstructs these patches to explicitly correct biases inherited from the older model.  
The integration of these two modules effectively rectifies teacher‐originated defects, significantly mitigating catastrophic forgetting.

In summary, the key contributions of this work for domain continual medical image segmentation are:
\begin{itemize}
	\item We are the first to address teacher‐originated defects, a critical yet overlooked challenge in existing distillation‐based continual segmentation methods.
	\item We propose the TKRL framework to simultaneously rectify knowledge gaps and biases, thereby preventing the propagation of inherent defects from older models.
	\item The Probe‐augmented Class Distillation module systematically generates boundary‐directed knowledge probes to uncover and transfer underrepresented knowledge from the older model, bridging knowledge gaps.
	\item The Variance‐guided Masked Autoencoder adaptively reconstructs high‐uncertainty semantic patches through multi‐level variance measures, effectively correcting biased knowledge inherited from previous models.
\end{itemize}

\section{Related Work}

\subsection{Domain Continual Learning \& Knowledge Distillation}
Continual learning has attracted increasing attention due to its ability to incrementally integrate new concepts without discarding previously acquired knowledge \cite{wang2024comprehensive}. Within this broader paradigm, domain continual learning poses unique challenges, particularly in medical image segmentation scenarios. Segmentation models frequently encounter new imaging modalities, varying scanning protocols, or diverse patient populations, all leading to continuous domain shifts \cite{gonzalez2023lifelong}. As these shifts accumulate, models become prone to catastrophic forgetting, progressively losing previously learned anatomical structures or segmentation boundaries \cite{perkonigg2021dynamic}. Recent studies have explored various solutions, including regularization‐based methods \cite{zhang2023s,Bay_BiasPruner_MICCAI2024}, replay‐based strategies \cite{li2022domain,li2024dual}, and parameter‐isolation approaches \cite{Che_LowRank_MICCAI2024}. Despite these advances, effectively mitigating catastrophic forgetting in domain continual segmentation remains a significant open challenge.

Among these approaches, knowledge distillation has emerged as a particularly effective strategy to mitigate catastrophic forgetting. By transferring learned knowledge from an older model (teacher) to a newer model (student), knowledge distillation seeks to preserve crucial representations, thus preventing the overwriting of previously acquired information when new domains are introduced \cite{hinton2015distilling,li2017learning,yang2022uncertainty,zhu2024boosting}. However, most distillation‐based methods implicitly assume that the teacher model is comprehensive and free from significant defects \cite{li2024continual}. This assumption rarely holds true in medical image segmentation tasks, which commonly suffer from data scarcity, noisy annotations, and domain heterogeneity \cite{mall2023comprehensive}. Such limitations inevitably lead to inherent teacher‐originated defects, including knowledge gaps (e.g., failure to capture subtle anatomical structures) and biases (e.g., systematic boundary errors due to inconsistent annotations). Consequently, the distillation process unintentionally propagates these flaws to subsequent models, thereby exacerbating catastrophic forgetting and impairing long‐term model performance.

\subsection{Data Augmentation \& Masked Autoencoders}

Data augmentation (DA) has been widely employed as a fundamental technique to enhance the robustness of medical segmentation models. By introducing various transformations or synthesizing additional training samples, DA effectively expands the observed data distribution, alleviating overfitting and improving model robustness \cite{garcea2023data, ouyang2022causality}. Despite these advantages, conventional DA methods are inherently limited by their reliance on the original data distribution—they cannot introduce genuinely novel knowledge or uncover features that the teacher model initially failed to learn \cite{zhu2021class, su2023rethinking, zuo2024hierarchical}. Consequently, DA remains insufficient for addressing knowledge gaps within teacher models in continual segmentation settings.

Recently, masked autoencoders (MAEs) have emerged as a powerful approach within self‐supervised learning paradigms. MAEs improve model robustness by training networks to reconstruct masked regions from partial inputs, thereby enhancing representation learning and generalization \cite{he2022masked}. Applied to medical imaging scenarios \cite{zhou2023self,wang2023swinmm,dai2023swin}, MAEs have shown promise in capturing rich semantic features. However, in domain continual segmentation, standard MAEs typically employ random masking strategies without mechanisms to identify or prioritize regions that may be highly uncertain or systematically biased. Such randomness limits MAEs' ability to explicitly rectify inherited biases, thereby inadequately addressing critical teacher‐originated defects \cite{zhai2023masked,liu2024continual}.

\subsection{Summary and Motivation}

Existing methods for domain continual medical image segmentation exhibit notable limitations, largely due to implicit assumptions that teacher models provide complete and error-free knowledge. Traditional distillation strategies overlook inherent defects within teacher models, DA cannot recover knowledge never captured by the teacher, and MAEs lack targeted mechanisms to correct teacher-originated biases.

Importantly, TOD are conceptually distinct from prior views of teacher error and coverage limitations, as they arise at the level of model representations and decision boundaries rather than at the prediction or data level. While prior works mainly address local prediction errors or data-centric coverage insufficiency, in distillation-based continual segmentation, incomplete coverage and annotation-induced biases can become internalized by the teacher model and persist as model-level defects that are neither directly observable through outputs nor recoverable via standard distillation or data augmentation.

These limitations motivate our TKRL framework, which introduces two complementary modules: (1) PCD to uncover underrepresented knowledge, and (2) VMA to selectively correct biased representations. Together, TKRL effectively mitigates teacher-originated defects, reducing catastrophic forgetting and improving performance in domain continual segmentation.

\begin{figure*}[t]
	\centering
	\includegraphics[width=\textwidth]{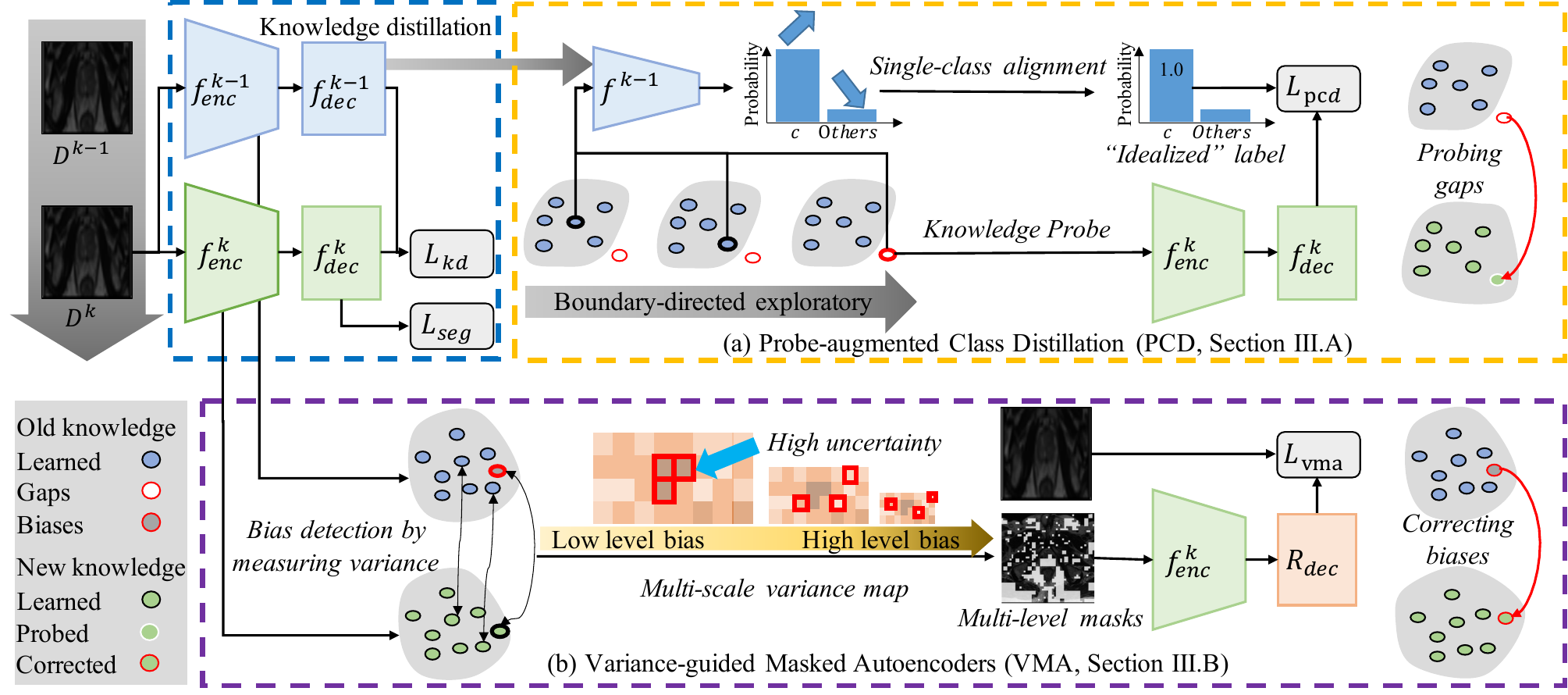} 
	\caption{
		TKRL is proposed to rectify teacher-originated defects in domain continual segmentation.
		(a) Probe-augmented Class Distillation probes and transfers previously gapped information to the new model, addressing knowledge gaps.
		(b) Variance-guided Masked Autoencoder corrects biased knowledge identified by high-uncertainty patches, ensuring effective bias correction.
	} 
	\label{framework}
\end{figure*}

\section{Method}
To explicitly address teacher‐originated defects, we propose a novel distillation‐based framework, termed \textbf{Targeted Knowledge Rectification Learning (TKRL)}. The TKRL framework aims to rectify both knowledge gaps and biases inherent in teacher models, thereby preventing error propagation and mitigating catastrophic forgetting. As illustrated in Fig.~\ref{framework}, TKRL operates within a standard knowledge distillation pipeline but introduces two specialized modules: (1) \textbf{Probe‐augmented Class Distillation (PCD, Section~\ref{sec:PCD})}, designed to actively probe the teacher model's latent feature space and distill previously overlooked knowledge, thereby addressing knowledge gaps; and (2) \textbf{Variance‐guided Masked Autoencoder (VMA, Section~\ref{sec:VMA})}, which detects and selectively corrects biased knowledge by reconstructing high‐uncertainty semantic regions.

In the context of domain continual medical image segmentation, TKRL facilitates the segmentation of the same target across multiple sequentially encountered datasets from different domains, denoted as \(D^1, D^2, \dots, D^K\). Each domain \(D^k\) is characterized by distinct imaging properties and comprises image‐label pairs \(\bigl(x^k,\, y^k\bigr)\), where \(x^k\) represents the input image and \(y^k\) the corresponding segmentation labels. The model version \(f^k\) indicates the state of the model \(f\) after training on the \(k^\text{th}\) domain.

\subsection{Probe-augmented Class Distillation against Gaps}
\label{sec:PCD}

\begin{figure}[t]
	\centering
	\includegraphics[width=0.5\textwidth]{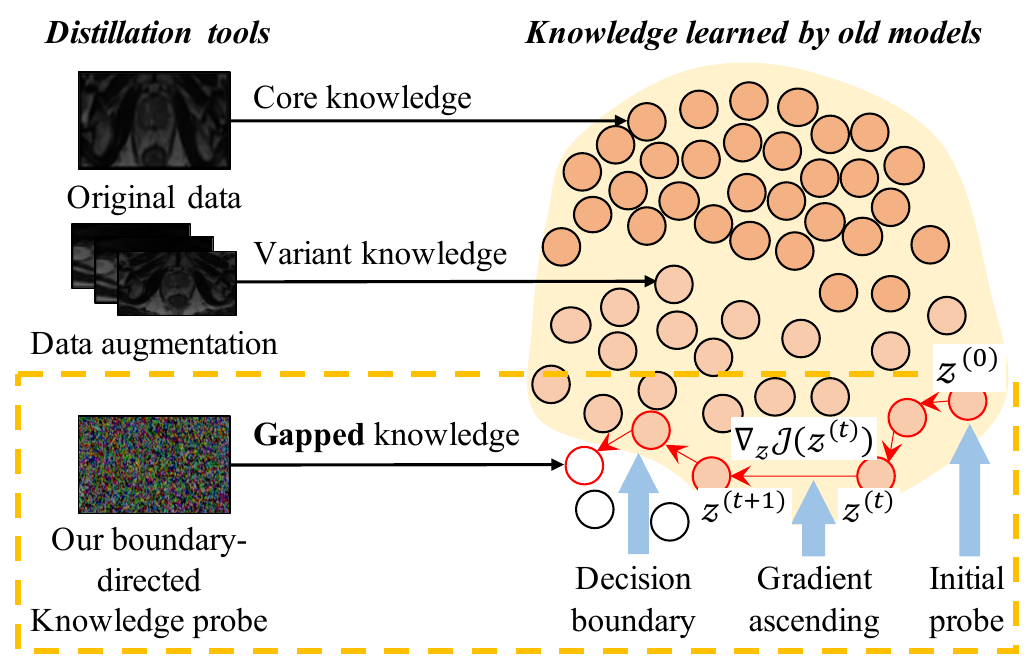} 
	\caption{
		Boundary-directed knowledge probes effectively "break through" existing decision boundaries, enabling exploration and distillation of underrepresented knowledge regions. Comparisons:
		(1) \textit{Distillation with Original Data} confines knowledge transfer to well-covered regions of the original training data.
		(2) \textit{Distillation with Augmented Data} primarily introduces variations near the existing data manifold, rarely accessing unexplored knowledge.
		(3) \textit{Distillation with Knowledge Probes (Our method)} deliberately explores the boundary-adjacent regions to discover previously neglected knowledge.
	} 
	\label{pkd}
\end{figure}

Our PCD (Fig.~\ref{framework}(a)) innovatively generates boundary‐directed knowledge probes via gradient ascent to uncover and transfer underrepresented knowledge from the old model, thereby bridging knowledge gaps. Although knowledge distillation can help retain previously acquired representations in continual learning, the old model often harbors "knowledge gaps"—that is, rare or boundary features insufficiently learned during its original training. Traditional data‐centric distillation, whether employing original or augmented data, struggles to activate these rarely accessed regions, causing subsequent models to overlook them and thus aggravating forgetting. By contrast, PCD formulates optimized input signals, termed \textit{knowledge probes}, to deliberately stimulate latent decision boundaries in the old model (Fig.~\ref{pkd}). This approach diverges from conventional distillation by explicitly extending the model’s learned decision boundaries, thereby ensuring that rarely captured features are transferred forward.

\textbf{Boundary‐Directed Knowledge Probes.}
To extend beyond the old model’s typical feature coverage, gradient ascent is performed in the input space to strongly activate the old model’s target class \(c\) (e.g., a foreground anatomical structure). This process "reverse‐engineers" inputs that actively engage the old model’s underutilized features, thereby breaking through existing knowledge boundaries. Compared with random strategies (e.g., naive random noise or conventional data augmentation), these boundary‐directed probes have a clear objective and offer a more systematic approach to exposing the old model’s weakest links (Fig.~\ref{pkd}).
Formally, given the old model \( f^{k-1} \) with the probability \( f^{k-1}_c(z) \) for target class \( c \), an input probe  \( z \) is discovered by maximizing: 
\begin{equation} 
	\mathcal{J}(z) = p^{k-1}(y = c|z) - \text{TV}(z), 
\end{equation}
where \(p^{k-1}(y = c|z) = f^{k-1}_c(z) \) and \(\text{TV}(z)\) is a Total Variation (TV) regularization term applied for smoothing \(z\). 
The probe \( z \) is initialized from random noise \( z^{(0)} \) and then iteratively updated via gradient ascent:
\begin{equation} 
	z^{(t+1)} = z^{(t)} + \alpha \cdot \nabla_z \mathcal{J}(z^{(t)}),
	\label{7}
\end{equation}
until \(\mathcal{J}(z)\) approaches 1, serving as the threshold for the knowledge boundary. Consequently, when \(p^{k-1}(y = c|z)\) nearly reaches 1, the old model’s decision boundary has been pushed to its extremes, revealing rarely activated or underrepresented features.

\textbf{Single‐Class Alignment for Stable Distillation.}
After generating a set of probes \(Z = \{z_1, z_2, \ldots, z_n\}\) for class \(c\), the new model \(f^k\) is aligned to recognize these probes primarily as class \(c\). By focusing on a single "idealized" label (assigning class \(c\) for the probe and 0 for others), the stable transfer of these newly revealed boundary features is ensured. This single‐class alignment mitigates confusion from irrelevant categories within the probes, thereby maximizing the benefit of the old model’s uncovered knowledge regions. Specifically, the following loss is minimized:
\begin{equation}
	\mathcal{L}_{pcd} = -\frac{1}{|Z|} \sum_{z \in Z} \log(f^{k}_c(z)),
	\label{loss_PCD}
\end{equation}
where \( f^{k}_c(z) \) is the predicted probability of class \( c \) by the new model. 
Here, \( |Z| = n \) represents the number of probes generated for the teacher model, covering all previous domains. 
The value of \( n \) is fixed and independent of the number of domains. 
When learning a new domain, \( n \) probes are regenerated for each class to capture the most informative decision‐boundary features of the teacher model. 
In practice, \( n \) is set equal to the batch size, which ensures computational consistency with the training data.

\textbf{Summary of Advantages.} 
PCD is a novel, non-data-centric, augmentation-based distillation approach designed to bridge knowledge gaps, offering two key benefits for domain continual segmentation: 
(1) \textit{Broader Knowledge Coverage}: Gradient-driven probes actively discover neglected regions of the old model, effectively preserving rare or boundary patterns that would otherwise remain underrepresented. 
(2) \textit{Stable Knowledge Transfer}: Single-class alignment avoids noisy multi-class interactions, enabling precise and stable transfer of newly uncovered features.

\subsection{Variance-guided Masked Autoencoder against Biases}
\label{sec:VMA}

Our VMA (Fig.~\ref{framework}(b)) leverages multi‐level uncertainty to guide patch masking and adaptively reconstruct critical semantic areas, thereby correcting biases inherited from the old model. In older models, such biases may appear as ambiguous organ boundaries, mislabeled regions, or incomplete contextual understanding. Although MAEs have demonstrated strong capability in enhancing visual representations, conventional random masking lacks the specificity required to target semantically critical regions—particularly uncertain anatomical boundaries that are prone to bias. In contrast, VMA is a variance‐guided approach that builds on the robust representations of MAE by detecting, masking, and reconstructing high‐uncertainty patches to effectively correct these potential biases.

MAEs provide an important theoretical foundation for this design. Reconstructing corrupted inputs encourages the model to capture complete and unbiased semantic information. MAEs have been shown to improve representation robustness \cite{he2022masked}, while they have also demonstrated efficiency in continual learning for classification tasks \cite{zhai2023masked}. Moreover, their effectiveness has been validated in continual test-time adaptation by mitigating accumulated distribution shifts \cite{liu2024continual}. Building on these insights, our VMA extends MAE into a variance-guided form tailored for identifying and correcting teacher-originated biases.

\textbf{Bias Detection on Multi‐Level Uncertainty.}  
To identify potential biases, VMA assesses the variance between the old and new models across multiple feature levels. High variance reflects conflicts between the teacher’s representation and the student’s updated understanding. The student, trained under ground-truth supervision on the new domain, aligns more closely with the true distribution, whereas the teacher retains domain-specific biases from prior learning. Their discrepancies therefore directly indicate biased regions: low variance denotes consistent and reliable semantics, while high variance reveals outdated or erroneous teacher knowledge. Unlike teacher-only confidence or entropy—which may remain high even for incorrect predictions—the teacher–student comparison grounds bias estimation on a supervised reference, making the variance a natural and quantitative proxy for teacher-originated bias.

By comparing feature representations from both models at multiple scales and spatial locations, VMA effectively pinpoints regions prone to bias (e.g., ambiguous organ boundaries). Specifically, both the frozen old model \(f^{k-1}\) and the new model \(f^k\) process the same input image, generating feature maps at multiple scales:
\[
\{ F_{\text{old}}^{(l)}, F_{\text{new}}^{(l)} \}_{l=1}^4
\]
where \(l\) is the feature level index. The uncertainty score \(U^{(l)}(m, n)\) at a spatial position \((m, n)\) is defined by the variance, computed over the feature channels, of the difference between the corresponding features of the old and new models:
\begin{equation}
	U^{(l)}(m, n) = \text{Var}(F_{\text{old}}^{(l)}(m, n) - F_{\text{new}}^{(l)}(m, n)).
\end{equation}
where \(\text{Var}\) denotes the variance along the channel dimension.

\textbf{Multi‐Level Mask Construction.}  
A non‐uniform masking strategy is employed to detect and correct biases across different resolutions. Since features at different scales contain diverse semantic information \cite{tian2022multi}, the multi‐level mask construction enables bias correction for both local details and global structures. For each feature level \(l\), the uncertainty scores \(U^{(l)}\) are independently ranked, and the top 10\% of positions with the highest scores are selected as high‐uncertainty regions. These positions are then mapped back to the original image coordinates to form partial masks \(M_l\). The final mask \(M\) is obtained by aggregating these multi‐level masks via a logical OR operation:
\begin{equation}
	M = M_1 \lor M_2 \lor M_3 \lor M_4,
\end{equation}
thereby ensuring a comprehensive capture of biases detected across all levels.

\textbf{Adaptive Reconstruction with Learnable Masks.} 
To flexibly reconstruct masked regions at multiple scales, the fixed patch strategy used in traditional MAEs \cite{he2022masked} is replaced with \textit{learnable} mask tokens \( r \). In addition, a lightweight MLP-based decoder \( R_{dec} \) reconstructs the masked patches without discarding their encoded representations. This decoder follows an upscaling pipeline similar to that of SegFormer \cite{xie2021segformer}.
Specifically, the final VMA input \( o \) is constructed as:
\begin{equation}
	o = x \odot (1 - M) + r \odot M,
\end{equation}
where \( x \) is the input image, \( M \) is the binary non-uniform mask, and \(\odot\) denotes element-wise multiplication. The decoder then processes the multi-scale feature maps \(\{ F_{\text{old}}^{(l)}(o), F_{\text{new}}^{(l)}(o) \}_{l=1}^4\) and outputs the reconstructed image:
\[
x_o  = R_{dec} (\{ F_{\text{new}}^{(l)}(o) \}_{l=1}^4)
\]
The reconstruction is enforced via the mean square error (MSE) loss: 
\begin{equation}
	\mathcal{L}_{\text{vma}} = \text{MSE}(x_o, x),
	\label{loss_VMA}
\end{equation}
minimizing which encourages VMA to correct high-uncertainty regions, thereby alleviating the old model’s potential biases.

\textbf{Summary of Advantages.} 
VMA adopts a \textit{multi‐level variance‐driven} MAE paradigm that adaptively detects and corrects knowledge biases. By measuring the variance between the old and new models, it identifies high‐uncertainty regions and flexibly reconstructs these areas using learnable masks. This approach enables comprehensive bias correction across various feature levels—from local textures to global semantics—ensuring more robust segmentation results in a continual learning setting.

\subsection{Training  Loss and Strategy}
\label{training_loss}

The overall loss function for TKRL integrates three components:
\begin{equation}
	\mathcal{L}_{TKRL} = \mathcal{L}_{dis} + \lambda_1\mathcal{L}_{pcd} + \lambda_2\mathcal{L}_{vma}
	\label{loss_TKRL}
\end{equation}
where \(\mathcal{L}_{dis}\) is the traditional distillation‐based loss for continual segmentation, ensuring the preservation of knowledge from previous domains while adapting to new ones; \(\mathcal{L}_{pcd}\) originates from the Probe‐augmented Class Distillation module (Eq.~\ref{loss_PCD}), which probes and transfers underrepresented knowledge from the old model; and \(\mathcal{L}_{vma}\) comes from the Variance‐guided Masked Autoencoder module (Eq.~\ref{loss_VMA}), which corrects biased representations via targeted reconstruction. The hyperparameters \(\lambda_1\) and \(\lambda_2\) control the relative contributions of the PCD and VMA modules, respectively.

Within TKRL, the distillation loss \(\mathcal{L}_{dis}\) combines the preservation of previously acquired knowledge with the adaptation to new domains:
\begin{equation}
	\mathcal{L}_{dis} = \mathcal{L}_{seg} + \lambda \mathcal{L}_{kd},
	\label{loss_dis}
\end{equation}
where \(\lambda\) is set to 0.001. Here, \(\mathcal{L}_{seg}\) comprises both Cross‐Entropy and Dice losses to ensure accurate pixel‐level predictions alongside robust global understanding. Simultaneously, the knowledge distillation term \(\mathcal{L}_{kd}\) leverages pixel‐wise cross‐entropy to align the new model \(f^{k}\) with the old model \(f^{k-1}\), thereby transferring detailed segmentation outputs:
\begin{equation}
	\mathcal{L}_{kd} = - \frac{1}{|\mathcal{I}|} \sum_{i \in \mathcal{I}} f^{k-1}(x_i^k) \cdot \log(f^{k}(x_i^k))
	\label{loss_kd}
\end{equation}
where \(\mathcal{I}\) indexes all pixels in the image. Reinforcing pixel-wise consistency in this manner preserves essential local details critical for medical image segmentation.

\textbf{Probe Optimization Decoupled from Training.}  
The optimization of probes is decoupled from the network training stage to avoid interference with convergence. 
During the gradient‐ascent phase in the PCD module, probes are optimized exclusively on the frozen teacher network to explore its decision boundaries, while the parameters of both the teacher and the student models remain unchanged. 
This process terminates once the probe confidence \(p^{k-1}(y=c|z)\) reaches a fixed boundary threshold (set to 1.0 in our experiments). 
After all class‐wise probes are generated, the PCD loss \(\mathcal{L}_{pcd}\) is activated to train the new model using these fixed probes as boundary‐aware knowledge carriers. 
In this decoupled optimization, the probe search phase ensures that the subsequent distillation and reconstruction training proceed smoothly without disrupting model convergence.

\textbf{Toggle‐Based Training Strategy for Convergence.}  
To ensure convergence and effective integration between modules, the two proposed components (PCD and VMA) are trained in an alternating manner. 
In one iteration, model parameters are updated using the probe‐based distillation loss \(\mathcal{L}_{pcd}\); in the next iteration, they are updated using the reconstruction loss \(\mathcal{L}_{vma}\). 
This toggle‐based strategy prevents conflicting gradient updates between modules, since PCD aims to amplify feature discrepancies by exploring boundary knowledge, while VMA minimizes these discrepancies through reconstruction of uncertain regions. 
By allowing each module’s optimization to consolidate before the next is applied, the training process achieves a balanced integration between knowledge exploration and refinement.

These design choices are introduced to improve training stability: probe generation is decoupled from student optimization, and the alternating update scheme mitigates gradient interference between boundary exploration (PCD) and reconstruction (VMA).

\section{Experimental Setting}

\textbf{Datasets:}  
The framework's capability is evaluated on three specialized datasets for medical image segmentation: MRI prostate segmentation~\cite{liu2020shape}, MRI hippocampus segmentation~\cite{memmel2021adversarial}, and polyp segmentation~\cite{ali2023multi}. 
Each dataset comprises multiple domains from different institutions with varying acquisition protocols and equipment. 
Unless stated otherwise, images are resized to \(192 \times 192\) pixels and normalized to the range \([0, 1]\).
The domain order in training is designed to simulate a progressive domain-incremental process, starting from larger or more stable domains and gradually moving toward smaller or more heterogeneous ones.

\begin{enumerate}
	\item \textit{Prostate MRI Dataset } consists of T2-weighted MRI images from six centers.
	The task sequence follows the order RUNMC (30) → BMC (30) → I2CVB (19) → UCL (13) → BIDMC (12) → HK (12), which aligns with both the chronological release of data and the increasing degree of heterogeneity. 
	This order enables a gradual transition from homogeneous imaging protocols to highly diverse acquisition conditions, reflecting a realistic domain-incremental learning process.
	
	\item \textit{Hippocampus MRI Dataset } includes 3D MRI brain scans. 
	The task sequence is defined as Decathlon (195) → Dryad (25) → Harp (68), following the principle of decreasing dataset size and increasing imaging variability—from high-quality, large-sample data to smaller and noisier scans. 
	Images are cropped to a volume of interest (VOI) before resizing and normalization.
	
	\item \textit{Polyp Dataset } comprises colonoscopy images from six centers. 
	The training sequence C1 (256) → C2 (301) → C3 (457) → C4 (227) → C5 (208) → C6 (88) is designed to simulate the clinical expansion from existing centers to newly added ones with distinct imaging characteristics, such as variations in illumination, color distribution, and resolution. 
	This progression establishes a realistic multi-center domain shift scenario for continual segmentation.
\end{enumerate}

\textbf{Implementation Details:}  
The SegFormer architecture \cite{xie2021segformer} is employed as the backbone and fine-tuned with loss weights \(\lambda_1 = \lambda_2 = 0.001\). Training starts with an initial learning rate of \(2 \times 10^{-4}\), which decays by a factor of 0.99 each epoch. During the continual learning phases, the learning rate is adjusted to \(1 \times 10^{-4}\). Models are trained on a GeForce RTX 4070 GPU for 30 epochs per domain with a batch size of 16. The datasets are split into 60\% for training, 15\% for validation, and 25\% for testing. The best model is selected based on validation performance and subsequently evaluated on the test set. A fixed random seed ensures reproducibility in data shuffling, model initialization, and the training process.

\textbf{Evaluation Metrics:}  
Segmentation performance is measured using the Dice Similarity Coefficient (DSC). After training on dataset \(D_i\), the model's DSC on dataset \(D_j\) is denoted as \(DSC_{i,j}\). For continual learning, the following metrics are employed: 
\begin{enumerate}
	\item \textit{Backward Transfer (BWT):}  
	\[
	BWT = \frac{1}{K-1} \sum_{i=1}^{K-1} \left( DSC_{K,i} - DSC_{i,i} \right),
	\]
	where a negative BWT indicates forgetting.
	
	\item \textit{Average Accuracy (AVG):}  
	\[
	AVG = \frac{1}{K} \sum_{i=1}^{K} DSC_{K,i}.
	\]
	
	\item \textit{Relative Backward Transfer (rBWT):}  
	\[
	rBWT = \frac{1}{K-1} \sum_{i=1}^{K-1} \frac{DSC_{K,i} - DSC_{i,i}}{DSC_{i,i}}.
	\]
	
	\item \textit{Relative Average Accuracy (rAVG):}  
	\[
	rAVG = \frac{1}{K} \sum_{i=1}^{K} \frac{DSC_{K,i}}{DSC_{i}},
	\]
	where \(DSC_{i}\) denotes the performance on \(D_i\) when training is performed on all datasets.
\end{enumerate}
These relative metrics account for varying learning ceilings across modalities, thereby reducing assessment bias.

\begin{table*}[ht] 
	\centering 
	\caption{
		The middle block compares the proposed TKRL framework with state-of-the-art (SOTA) methods, demonstrating its advantages and effectiveness, while the bottom block presents ablation studies quantifying the contribution of the individual modules. Performance on all domain datasets is reported at the final time step. AVG denotes average performance and BWT indicates the degree of forgetting. \textbf{Bold} highlights the best results.
	} 
	\label{table: compare} 
	\begin{tabular}{l|cc|cc|cc|cc|cc|cc} 
		\hline 
		\multirow{2}{*}{\textbf{Method}} & \multicolumn{4}{c|}{\textbf{Prostate}} & \multicolumn{4}{c|}{\textbf{Hippocampus}} & \multicolumn{4}{c}{\textbf{Polyp}} \\
		\cline{2-13}
		& \textbf{AVG} & \textbf{rAVG} & \textbf{BWT} & \textbf{rBWT} & \textbf{AVG} & \textbf{rAVG} & \textbf{BWT} & \textbf{rBWT} & \textbf{AVG} & \textbf{rAVG} & \textbf{BWT} & \textbf{rBWT} \\
		\hline 
		\multicolumn{13}{c}{\textit{Baseline Methods}} \\
		\hline 
		Joint & 88.73 & / & / & / & 90.81 & / & / & / & 60.66 & / & / & / \\ 
		SEQ & 83.75 & 94.39 & -4.57 & -5.24 & 75.06 & 91.74 & -10.16 & -14.12 & 53.82 & 88.11 & -2.22 & -4.25 \\ 
		\hline 
		\multicolumn{13}{c}{\textit{SOTA Methods}} \\
		\hline 
		MAS & 85.07 & 95.90 & -2.93 & -3.33 & 75.58 & 92.56 & -9.07 & -12.54 & 55.69 & 91.24 & -2.04 & -3.99 \\
		EWC & 84.02 & 94.67 & -2.23 & -2.48 & 75.93 & 93.03 & -8.59 & -11.89 & 53.47 & 89.12 & -1.46 & -1.79 \\
		KD & 84.19 & 94.87 & -3.01 & -3.43 & 75.38 & 92.27 & -9.29 & -12.88 & 54.43 & 89.87 & -2.56 & -4.06 \\ 
		MiB & 84.14 & 94.80 & -3.07 & -3.50 & 75.89 & 92.95 & -8.68 & -12.04 & 54.44 & 89.87 & -2.53 & -4.02 \\
		PLOP & 84.13 & 94.79 & -3.09 & -3.52 & 75.86 & 92.92 & -8.71 & -12.09 & 54.42 & 89.84 & -2.56 & -4.07 \\
		TED & \textbf{86.27} & \textbf{97.27} & \textbf{-1.90} & \textbf{-2.12} & 77.24 & 94.85 & -6.59 & -9.15 & 55.36 & 91.11 & -3.86 & -6.36 \\
		\textbf{TKRL (Ours)} & 85.10 & 95.95 & -2.50 & -2.92 & \textbf{77.58} & \textbf{95.44} & \textbf{-5.89} & \textbf{-8.04} & \textbf{56.45} & \textbf{92.97} & \textbf{0.22} & \textbf{0.58} \\
		\hline 
		\multicolumn{13}{c}{\textit{Ablation Studies}} \\
		\hline 
		KD & 84.19 & 94.87 & -3.01 & -3.43 & 75.38 & 92.27 & -9.29 & -12.88 & 54.43 & 89.87 & -2.56 & -4.06 \\ 
		KD + PCD & 84.71 & 95.47 & \textbf{-2.13} & \textbf{-2.39} & 75.52 & 92.45 & -9.18 & -12.74 & 56.57 & 93.15 & -0.90 & -1.61 \\ 
		KD + VMA & 84.89 & 95.69 & -2.86 & -3.25 & 75.83 & 92.92 & -8.29 & -11.56 & \textbf{58.91} & \textbf{97.23} & -1.04 & -1.78 \\ 
		\textbf{TKRL (Ours)} & \textbf{85.10} & \textbf{95.95} & -2.50 & -2.92 & \textbf{77.58} & \textbf{95.44} & \textbf{-5.89} & \textbf{-8.04} & 56.45 & 92.97 & \textbf{0.22} & \textbf{0.58} \\
		\hline 
	\end{tabular} 
\end{table*}

\textbf{Baseline Methods:}  
The proposed TKRL is compared with leading continual learning strategies, categorized into:
\begin{enumerate}
	\item \textit{Baseline Methods}:  
	\textbf{Joint Training (Joint)} serves as an upper bound by training on all domains simultaneously, while \textbf{Sequential Fine-Tuning (SEQ)} serves as a lower bound by training sequentially with only a segmentation loss, thereby highlighting catastrophic forgetting. Both SEQ and Joint employ a combined cross-entropy and Dice loss.
	
	\item \textit{Regularization-based Methods}:  
	\textbf{Elastic Weight Consolidation (EWC)} \cite{kirkpatrick2017overcoming} and \textbf{Memory Aware Synapses (MAS)} \cite{aljundi2018memory} add penalties based on parameter importance for previous tasks, preserving critical knowledge.
	
	\item \textit{Distillation-based Methods}:  
	\textbf{Naive Knowledge Distillation (KD)} \cite{li2017learning} transfers knowledge from old to new models using a distillation loss. \textbf{MiB} \cite{cermelli2020modeling} addresses semantic distribution shifts in background classes. \textbf{PLOP} \cite{douillard2021plop} employs entropy-based pseudo-labels to mitigate background shift and forgetting. \textbf{TED} \cite{zhu2024boosting} enhances knowledge distillation by boosting diversity, accuracy, and stability.
\end{enumerate}
These baselines provide a comprehensive comparison for evaluating the effectiveness of the proposed framework.

\textbf{Rationale of SegFormer as Backbone.}  
SegFormer is adopted as the backbone for both TKRL and all baselines to ensure methodological consistency and fair comparison. 
This choice is intentional, as TKRL is designed to leverage the hierarchical and semantic representations provided by transformer-based architectures. 
The VMA relies on masked autoencoder principles and multi-scale hierarchical features, which are naturally offered by SegFormer’s pyramid encoder. 
Therefore, SegFormer serves as a practically aligned backbone for TKRL, enabling effective variance-guided reconstruction and knowledge rectification across domains.

\section{Results and Discussion}

\subsection{Quantitative Analysis}

\subsubsection{Comparison with Existing Methods}

Table~\ref{table: compare} indicates that TKRL consistently achieves top-tier or near top-tier performance across all three datasets, demonstrating strong robustness in domain continual medical image segmentation. A detailed comparison of TKRL against multiple state-of-the-art (SOTA) continual learning methods is provided below for each specific dataset.

\textbf{Prostate Dataset (Local Segmentation Constraints).}  
TKRL nearly attains the best performance on the Prostate dataset, confirming its robust ability to mitigate forgetting under class imbalance conditions, where the segmentation targets are relatively small. Specifically, TKRL attains an average DSC of 85.10\%, trailing only slightly behind the SOTA TED method (86.27\%). Moreover, it outperforms regularization‐based methods such as MAS (85.07\%) and EWC (84.02\%), underlining its effectiveness in maintaining segmentation accuracy. Additionally, TKRL achieves an rAVG of 95.95\%, with BWT and rBWT of -2.50\% and -2.92\%, respectively, reflecting solid knowledge retention that is second only to TED.

\textbf{Hippocampus Dataset (Global Semantic Focus).}  
TKRL outperforms all competing methods on the Hippocampus dataset, underscoring its advantage in capturing global semantics. Since the hippocampus images are VOI‐cropped, a broader global perception is required. TKRL records an average DSC of 77.58\%, surpassing TED (77.24\%), and achieves a notable rAVG of 95.44\%. In addition, BWT and rBWT values of -5.89\% and -8.04\%, respectively, outperform TED by margins of 0.70 and 1.11. When compared with regularization‐based methods like MAS or EWC, TKRL demonstrates at least a 1.56\% improvement in AVG and further outperforms the SEQ baseline (75.06\%) by more than 2.5\%, confirming a strong capacity for integrating new domain knowledge without sacrificing previously acquired information.

\begin{table*}[t] 
	\centering 
	\caption{
		Hyperparameter analysis of the Probe-augmented Class Distillation (PCD). 
		(a) The upper part analyzes different knowledge boundary thresholds, showing that a fully maximized boundary (1.00) achieves the best trade-off between knowledge exploration and training stability. 
		(b) The lower part compares different numbers of probes \(n\). Setting \(n\) equal to the batch size yields the best overall performance, while larger \(n\) values bring negligible or no improvement but increase computational cost.
	}
	\label{table:pcd} 
	\begin{tabular}{l|cc|cc|cc|cc|cc|cc} 
		\hline 
		\multirow{2}{*}{\textbf{Method}} & \multicolumn{4}{c|}{\textbf{Prostate}} & \multicolumn{4}{c|}{\textbf{Hippocampus}} & \multicolumn{4}{c}{\textbf{Polyp}} \\
		\cline{2-13}
		& \textbf{AVG} & \textbf{rAVG} & \textbf{BWT} & \textbf{rBWT} & \textbf{AVG} & \textbf{rAVG} & \textbf{BWT} & \textbf{rBWT} & \textbf{AVG} & \textbf{rAVG} & \textbf{BWT} & \textbf{rBWT} \\
		\hline 
		{Thresholds} & \multicolumn{12}{c}{\textit{Knowledge Boundary Thresholds}} \\
		\hline 
		0.80 & 83.89 & 94.54 & -3.33 & -3.75 & \textbf{75.55} & \textbf{92.48} & \textbf{-9.14} & \textbf{-12.69} & 54.67 & 89.85 & -1.94 & -3.68 \\
		0.90 & 84.64 & 95.40 & -2.21 & -2.49 & 75.55 & 92.48 & -9.14 & -12.69 & 55.97 & 91.91 & -1.63 & -3.07 \\
		0.95 & 83.89 & 94.54 & -3.33 & -3.76 & 75.51 & 92.43 & -9.20 & -12.77 & 56.36 & 92.72 & -1.18 & -2.19 \\
		\textbf{1.00 (Ours)} & \textbf{84.71} & \textbf{95.47} & \textbf{-2.13} & \textbf{-2.39} & 75.52 & 92.45 & -9.18 & -12.74 & \textbf{56.57} & \textbf{93.15} & \textbf{-0.90} & \textbf{-1.61} \\ 
		\hline 
		{Numbers} & \multicolumn{12}{c}{\textit{Number of Probes}} \\
		\hline 
		3n & 84.41 & 95.63 & -2.92 & -3.32 & \textbf{75.89}  & 92.38 &-9.41  &   \textbf{-12.17} &56.39  &92.69     &-0.12    &-2.09\\
		2n & 84.51  & 95.26 &  -2.66 &  -3.04 & 75.09 & \textbf{92.68}  &  -9.64   &  -12.20 & 56.57  & 92.92  & -1.98 &   -3.61\\
		\textbf{n (Ours)} & \textbf{84.71} & \textbf{95.47} & \textbf{-2.13} & \textbf{-2.39} & {75.52} & 92.45 & \textbf{-9.18} & -12.74 & \textbf{56.57} & \textbf{93.15} & \textbf{-0.90} & \textbf{-1.61} \\ 
		\hline 
	\end{tabular} 
\end{table*}

\textbf{Polyp Dataset (Complex Semantic Variability).}  
TKRL attains the highest overall accuracy for the Polyp dataset, highlighting its robustness under complex and variable segmentation targets. Specifically, TKRL reaches an average DSC of 56.45\%, edging out TED (55.36\%), and records an rAVG of 92.97\%. Notably, BWT and rBWT values of 0.22\% and 0.58\% indicate minimal to near‐zero forgetting, along with slight positive knowledge transfer from later to earlier tasks. These results demonstrate a strong capacity to handle complex polyp segmentation tasks without performance degradation on previous domains.

Nevertheless, a slight performance gap remains between TKRL and TED on the Prostate dataset, which can be attributed to both dataset characteristics and methodological design. The Prostate dataset contains relatively small and imbalanced target regions, where segmentation accuracy is highly sensitive to the stability of knowledge transfer. TED explicitly enhances the diversity and stability of distillation, thus showing an advantage in such localized, small‐target scenarios. In contrast, TKRL is specifically designed to rectify teacher‐originated defects—such as knowledge gaps and biases—which are more pronounced in tasks requiring global semantic reasoning or explicit bias correction, as seen in the Hippocampus and Polyp datasets. Therefore, this difference reflects methodological complementarity: TED performs better in stability‐dominated cases, whereas TKRL demonstrates superior adaptability in domain‐shifted and teacher‐defect scenarios.

In summary, TKRL exhibits an advantage across all three datasets. Whether the task requires localized segmentation (Prostate), broader global context (Hippocampus), or handling complex semantic variations (Polyp), TKRL consistently matches or outperforms SOTA alternatives while mitigating catastrophic forgetting. Although TED slightly surpasses TKRL on the Prostate dataset, the proposed approach outperforms TED on the Hippocampus and Polyp datasets, indicating excellent adaptability and robust anti‐forgetting capability.

\subsubsection{Ablation Study}
The bottom block of Table~\ref{table: compare} further quantifies the effectiveness of the proposed modules by incorporating them step by step into a naive KD baseline.

\textbf{Ablation of Probe‐augmented Class Distillation (PCD).}  
PCD effectively mitigates knowledge gaps when integrated into the KD framework, leading to improved DSC and reduced forgetting. For example, on the Prostate dataset, the combination KD + PCD increases the average DSC from 84.19\% to 84.71\% and improves BWT from -3.01\% to -2.13\%. On the Polyp dataset, the average DSC rises from 54.43\% to 56.57\% while BWT improves from -2.56\% to -0.90\%. These improvements demonstrate that actively probing the old model’s hidden representations enables the new model to retain richer knowledge across domains.

\textbf{Ablation of Variance‐guided Masked Autoencoder (VMA).}  
VMA provides targeted bias correction, yielding further accuracy gains and more effective mitigation of forgetting. Specifically, on the Polyp dataset, the combination KD + VMA achieves an average DSC of 58.91\%—the highest among the ablation settings—and reduces BWT to -1.04\%. Similar improvements on the Prostate and Hippocampus datasets confirm VMA’s ability to selectively reconstruct high‐uncertainty patches and enhance overall segmentation performance.

\textbf{Complementary Effects of PCD and VMA.}
The variation of ablation results across datasets reflects the complementary nature of the two modules. First, the relative contribution of each module depends on whether the dataset is more affected by {knowledge gaps} or by {knowledge biases}. (1) PCD primarily addresses knowledge gaps. In datasets where anatomical structures are consistent and spatially localized, such as Prostate imaging, forgetting during continual learning mainly arises from positional or structural variations that earlier domains fail to capture. Because the anatomical structure remains relatively stable, knowledge bias plays a smaller role. Consequently, KD+PCD achieves the strongest backward transfer (BWT =-2.13 \%) compared with KD (-3.01 \%) and KD+VMA (-2.86\%), indicating its effectiveness in retaining gap-related knowledge. 
(2) In contrast, VMA explicitly corrects knowledge biases. In datasets with high variability in shape, size, and appearance, such as Polyp images, boundary ambiguities and annotation noise are common. This variability amplifies biases inherited from the teacher model, while the impact of knowledge gaps becomes less dominant. Here, KD+VMA attains the highest average DSC (58.91\%) and near-zero forgetting (BWT = -1.04\%), surpassing KD+PCD (56.57\%, -0.90\%) and KD (54.43\%, -2.56\%).  Moreover, TKRL’s alternating optimization strategy enables PCD and VMA to function cooperatively without interference. Since PCD magnifies feature differences to explore boundary knowledge, whereas VMA reduces feature differences by reconstructing uncertain regions, alternating updates harmonize their objectives and allow the improvements from both modules to accumulate effectively.


\begin{table*}[t] 
	\centering 
	\caption{
		Hyperparameter analysis of Variance-guided Masked Autoencoder (VMA). (a) Compare the tables in the upper and lower parts, variance-guided masking achieves more targeted bias correction than random masking and consistently improves segmentation performance. (b) The bottom half reveals that a masking ratio of 0.1 generally offers an effective trade-off between preserving local details and maintaining global semantic coverage and such high ratios 0.75 are not beneficial for performance.
	}
	\label{table:vma} 
	\begin{tabular}{l|cc|cc|cc|cc|cc|cc} 
		\hline 
		\multirow{2}{*}{\textbf{Method}} & \multicolumn{4}{c|}{\textbf{Prostate}} & \multicolumn{4}{c|}{\textbf{Hippocampus}} & \multicolumn{4}{c}{\textbf{Polyp}} \\
		\cline{2-13}
		& \textbf{AVG} & \textbf{rAVG} & \textbf{BWT} & \textbf{rBWT} & \textbf{AVG} & \textbf{rAVG} & \textbf{BWT} & \textbf{rBWT} & \textbf{AVG} & \textbf{rAVG} & \textbf{BWT} & \textbf{rBWT} \\
		\hline 
		{Ratios} & \multicolumn{12}{c}{\textit{ Random Masking}} \\
		\hline 
		0.50 & 84.63  &95.38  &  -2.82 &  -3.18  & 75.36 &  \textbf{92.64} &   \textbf{-8.20}  & \textbf{-11.27}  &54.58  & 88.84   & -1.65  & -2.44 \\
		0.30 & 84.43  &95.29 &  -2.75 &  -3.54  &75.30  &  92.55  &  -8.29  & -11.40  & \textbf{54.86} &89.33  &  -1.32  &  -1.84\\
		0.20 & 84.62  &95.37 &-2.76  & -3.11  & 75.47    &92.24  &  -8.48 & -11.82  & 55.40  &  \textbf{90.74}  & \textbf{-1.30}&   \textbf{-1.27} \\ 
		0.10 & \textbf{84.73}  & \textbf{95.65}  &-2.93  &  -3.17  & 75.46  & 92.22   &  -8.50 &  -11.85  &54.55 & 88.80    & -1.71 &  -2.50\\
		0.05 & 84.68  & 95.43 &\textbf{-2.71} & \textbf{-3.06} & \textbf{75.50}  &  92.28  &-8.43 &-11.75  &54.70  &89.04  &-1.55  & -2.22\\
		\hline 
		{Ratios} & \multicolumn{12}{c}{\textit{Variance-guided Masking}} \\
		\hline 
		0.75 & 84.67  &95.43  &  -2.76 &   -3.11  & 75.27 &  92.51 & -8.34  & -11.47  &54.17  &88.43    &  -1.35  & -1.61\\
		0.50 & 84.62 & 95.38  &-2.61  &  -3.00& 75.68 & 92.65 &-9.16 & -12.67   &55.00 &  90.33 &-2.99  &-5.28\\
		0.30 & 84.79 & 95.59 & \textbf{-2.62} & \textbf{-2.96} & \textbf{75.87} & \textbf{92.97} & \textbf{-8.22} & \textbf{-11.47} & 58.42 & 96.40 & -1.70 & -3.01 \\
		0.20 & 84.85 & 95.63 & -2.92 & -3.32 & 75.76 & 92.82 & -8.39 & -11.70 & 58.72 & 97.16 & -1.08 & \textbf{-1.60} \\
		\textbf{0.10 (Ours)} & 84.89 & 95.69 & -2.86 & -3.25 & 75.83 & 92.92 & -8.29 & -11.56 & \textbf{58.91} & \textbf{97.23} & \textbf{-1.04} & -1.78 \\ 
		0.05 & \textbf{84.90} & \textbf{95.70} & -2.84 & -3.23 & 75.60 & 92.56 & -8.64 & -12.10 & 58.70 & 96.94 & -1.94 & -3.34 \\
		\hline 
	\end{tabular} 
\end{table*}

\subsubsection{Hyperparameter Analysis of PCD} Table~\ref{table:pcd} analyzes the impact of key hyperparameters in PCD, including the boundary setting and the number of probes, to determine their roles in optimizing knowledge probing and transfer performance.

\textbf{A Fully Maximized Knowledge Boundary Best Uncovers Hidden Knowledge in PCD.}  
As shown in the top portion of Table~\ref{table:pcd}, setting the boundary to 1.00 (i.e., having \(p^{k-1}(y = c|z)\) in Eq.~\ref{7} converge to 1) achieves the highest average DSC across all three datasets (84.71\% for Prostate, 75.52\% for Hippocampus, and 56.57\% for Polyp) and yields the most favorable BWT values (-2.13\%, -9.18\%, and -0.90\%, respectively). These results indicate that targeting full confidence maximally activates the old model’s latent class representations, thereby enriching the new model’s exposure to boundary‐adjacent features. In contrast, lower boundary settings (e.g., 0.80, 0.90, 0.95) either fail to adequately probe the old model’s unexpressed regions or result in stochastic and less stable probe generation. For instance, in the Hippocampus dataset, the 0.80 and 0.90 settings yield nearly identical performance, suggesting that the probing mechanism does not effectively activate below a threshold of 1.00. Therefore, using a boundary of 1.00 provides both a broader reach into the old model’s latent space and greater stability against random noise.

\textbf{Setting the Number of Probes Equal to the Batch Size Ensures Optimal Boundary Coverage with Minimal Overhead.}  
As shown in the lower part of Table~\ref{table:pcd}, increasing the number of probes \(n\) enables the teacher model to be queried with a larger and more diverse set of synthetic inputs, thereby expanding its boundary exploration in the feature space. 
However, the results demonstrate that setting \(n\) equal to the batch size achieves the best trade-off between segmentation accuracy and computational efficiency across all datasets. 
Further enlarging \(n\) (e.g., \(2n\) or \(3n\)) yields only marginal gains—less than 0.3\% on average—while increasing the computational cost almost linearly. 
This observation suggests that once \(n\) matches the batch size, the generated probes are already sufficient to cover the teacher model’s decision boundaries for distillation, and additional probes mainly introduce redundancy in boundary sampling. 
Therefore, \(n = \text{batch size}\) is adopted as the default configuration for all experiments.

\subsubsection{Hyperparameter Analysis of VMA}
Table~\ref{table:vma} analyzes the effects of masking ratio and masking strategy in VMA to investigate their roles in guiding bias correction and feature reconstruction during distillation.

\textbf{A 0.1 Masking Ratio Generally Balances Local and Global Semantic Correction in VMA.}  
In the bottom portion of Table~\ref{table:vma}, a masking ratio of 0.1 achieves balanced performance across the three datasets (84.89\% DSC for Prostate, 75.83\% for Hippocampus, and 58.91\% for Polyp) while maintaining relatively low BWT values (-2.86\%, -8.29\%, and -1.04\%, respectively). Notably, the optimal masking ratio can vary by dataset: for localized Prostate segmentation, a slightly smaller ratio may better preserve small-scale details; conversely, the Hippocampus dataset, which relies on broader contextual cues, benefits from a larger masking ratio (up to 0.30). Polyp segmentation, characterized by high variability in shape and location, gains from the moderate setting of 0.1. Overall, a masking ratio of 0.1 serves as a robust default choice—capable of selectively reconstructing high-uncertainty patches while retaining sufficient global structure to preserve comprehensive semantic integrity.

\textbf{Variance-Guided Masking Provides More Targeted Bias Correction.}
As shown in Table~\ref{table:vma}, variance-guided masking consistently outperforms random masking, confirming its advantage in identifying and correcting teacher-originated biases. Unlike random masking, which removes image patches indiscriminately and may obscure meaningful contextual cues, the variance-guided strategy selectively focuses on high-uncertainty regions corresponding to ambiguous or mislabeled areas in the teacher model. For example, in the Prostate dataset, variance-guided masking better preserves fine structural boundaries and reduces forgetting (BWT: $-2.86\%$ vs.\ $-2.93\%$); in the Hippocampus dataset, it highlights global contextual inconsistencies, yielding a higher average DSC ($75.83\%$ vs.\ $75.46\%$); and in the Polyp dataset, characterized by irregular shapes and strong annotation noise, it distinctly improves both accuracy and knowledge retention ($58.91\%$ vs.\ $54.86\%$). These results indicate that variance-guided masking achieves more targeted bias correction by adaptively reconstructing regions most prone to teacher bias.

\textbf{Excessively High Masking Ratios are Ineffective for Bias Correction.}
As shown in Table~\ref{table:vma}, excessively high masking ratios such as 0.5 and 0.75 lead to degraded performance compared with smaller ratios. For instance, when the masking ratio increases from 0.1 to 0.5, the average DSC on the \textit{Polyp} dataset drops from 58.91\% to 55.00\%, and the BWT deteriorates from $-1.04\%$ to $-2.99\%$. A similar decline is observed on the {Hippocampus} dataset and the {Prostate} dataset. Theoretically, masking in our framework aims to expose and correct localized teacher-originated biases, which seldom span the entire image. When the masking ratio becomes excessively high, it inevitably covers many unbiased regions, reducing the specificity of bias detection. Moreover, under the multi-scale setting of VMA, a ratio of 0.75 can obscure most of the input, making reconstruction difficult and weakening the model’s focus on truly biased regions. The results in Table~\ref{table:vma} confirm that moderate masking ratios (around 0.1) achieve the best trade-off between exposing biased areas and maintaining sufficient contextual information for reconstruction.
\begin{figure}[!t]
	\centering
	\includegraphics[width=\linewidth]{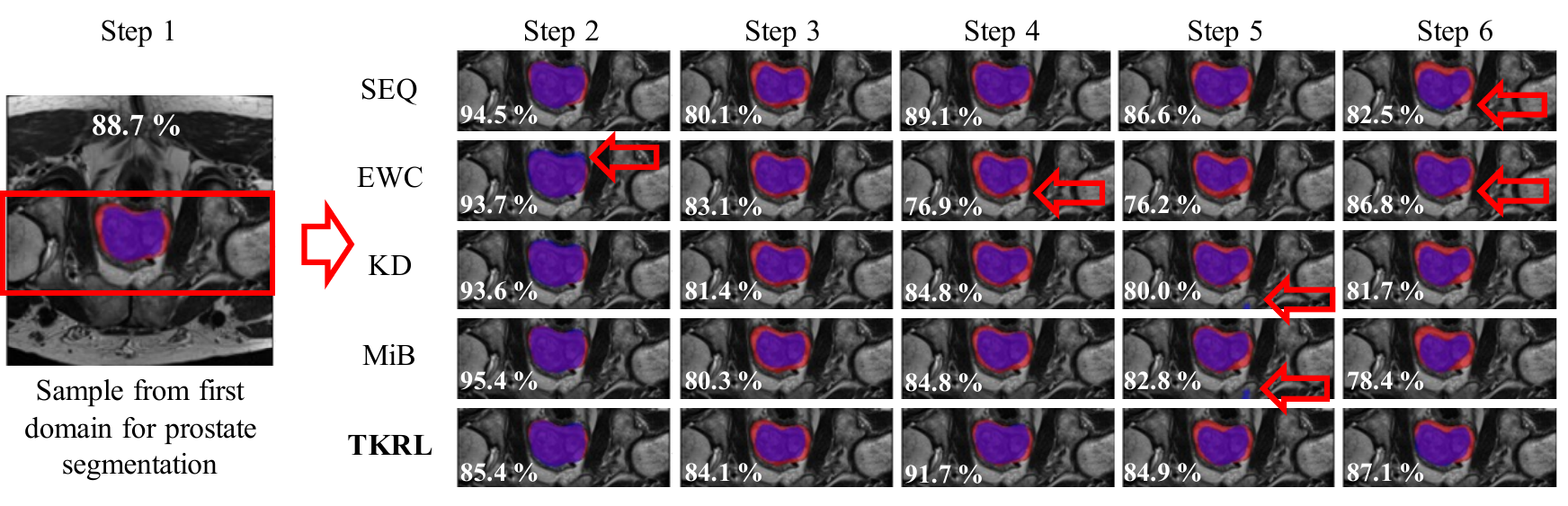}
	\caption{
		The performance trajectory of prostate segmentation on the initial domain illustrates the capacity of the proposed TKRL framework to mitigate catastrophic forgetting compared with alternative methods.  Red masks denote the ground-truth segmentation, while red arrows highlight key differences.
	}
	\label{continual_results}
\end{figure}

\subsubsection{Computational Overhead Analysis} Table~\ref{tab:flops} compares the per‐step computational cost of TKRL with representative continual learning methods to assess its efficiency using floating‐point operations (FLOPs), which provide a hardware‐independent estimate of computational overhead.
All FLOPs are computed using the \texttt{thop} library in Python under a unified input resolution of \(192 \times 192\). 
For SegFormer, one forward pass requires 1.898~G FLOPs and one backward pass approximately doubles this cost (3.796~G FLOPs). 

\textbf{TKRL Improves Performance without Incurring Excessive Computational Cost.}  
Baseline methods such as MAS and EWC require roughly 5.694~G FLOPs per step (forward + backward). 
Knowledge distillation‐based methods (KD, PLOP, and MiB) introduce an additional forward pass of the old model, resulting in 7.592~G FLOPs per step. 
TED further adds a noise‐driven distillation term, doubling the distillation cost to 15.184~G FLOPs. 
In contrast, TKRL maintains competitive efficiency with an average of 14.235~G FLOPs per step---lower than TED---while delivering superior segmentation performance. 
Specifically, TKRL alternates between the PCD step ($\approx$15.184~G) and the VMA step ($\approx$13.286~G) in a 1:1 toggle schedule, balancing boundary exploration and reconstruction within a comparable computational budget.  
Overall, these results indicate that the computational cost of TKRL remains comparable to existing distillation-based continual learning methods, and does not introduce prohibitive overhead despite the additional rectification components.

\begin{table}[t]
	\centering
	\caption{
		\textbf{Per-step computational cost (GFLOPs).}
		TKRL maintains comparable efficiency to other distillation-based methods while achieving superior performance.
	}
	\label{tab:flops}
	\setlength{\tabcolsep}{4.5pt} 
	\renewcommand{\arraystretch}{1.05} 
	\footnotesize 
	\begin{tabular}{lcc}
		\hline
		\textbf{Method} & \textbf{FLOPs (G)} & \textbf{Notes} \\
		\hline
		Baseline (Supervised) & $\approx$\,5.69 & forward + backward \\
		MAS / EWC & $\approx$\,5.69 & similar to baseline \\
		KD / PLOP / MiB & $\approx$\,7.59 & old fwd + new fwd + new bwd \\
		TED & $\approx$\,15.18 & KD + extra distillation \\
		\textbf{TKRL (avg.)} & $\approx$\,14.24 & 1:1 PCD–VMA toggle \\
		\quad PCD step & $\approx$\,15.18 & same as KD per step \\
		\quad VMA step & $\approx$\,13.29 & KD + reconstruction \\
		\hline
	\end{tabular}
\end{table}

\begin{figure}[h]
	\centering
	\includegraphics[width=\linewidth]{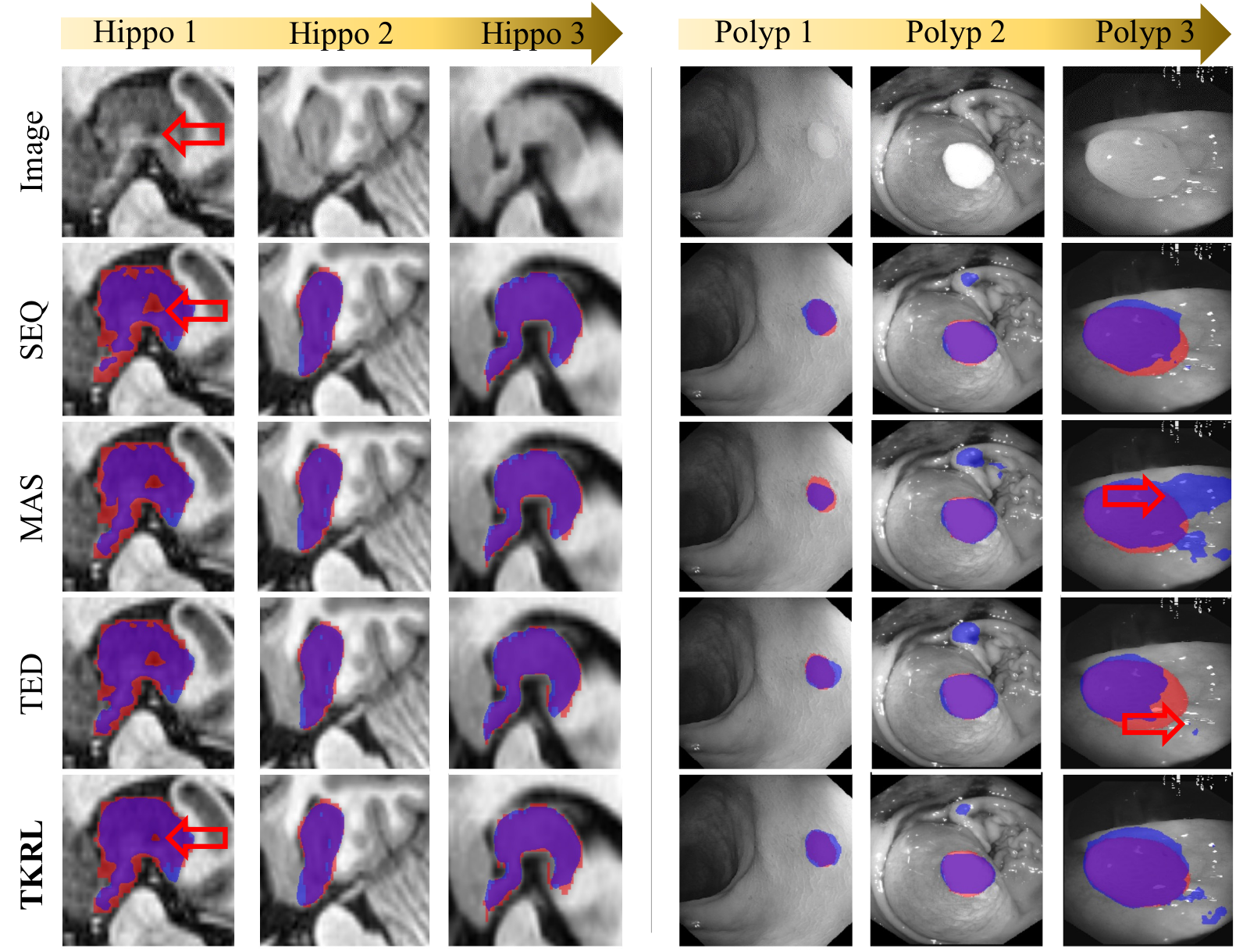}
	\caption{
		Visualization of segmentation results for the Hippocampus and Polyp datasets after training on their respective final domains, illustrating the superior performance of the proposed TKRL framework compared with other methods. Red masks represent the ground-truth segmentation, and red arrows indicate critical discrepancies.
	}
	\label{final}
\end{figure}
\subsubsection{Sensitivity to Key Hyperparameters and Stability Analysis.}
TKRL exhibits stable behavior under principled hyperparameter choices. For PCD (Tables \ref{table:pcd}), increasing the number of probe steps consistently improves performance until the boundary threshold reaches 1, indicating that deeper boundary exploration enhances knowledge discovery without destabilizing optimization under the decoupled probing scheme. For VMA (Tables \ref{table:vma}), the masking ratio directly affects reconstruction stability, with a ratio of 0.1 achieving the best balance between effective representation correction and stable training. Regarding loss weighting, maintaining a 1:1 ratio between \(\lambda_1 \) and \(\lambda_2 \) ensures balanced optimization objectives, and the toggle-based training strategy further stabilizes learning by preventing gradient interference, as discussed in Section \ref{training_loss}.

\begin{figure*}[!h]
	\centering
	\includegraphics[width=\linewidth]{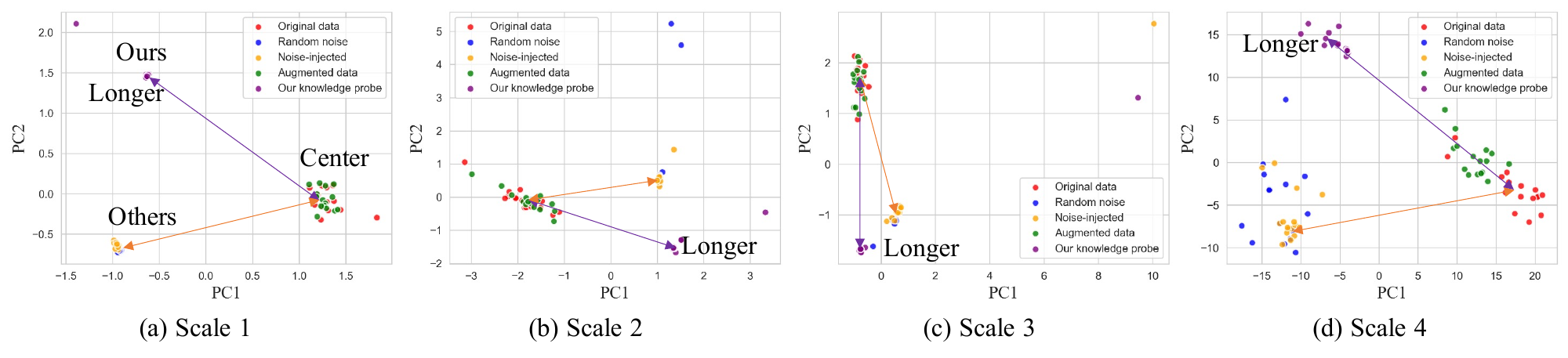}
	\caption{
		Visualization of knowledge distribution displays that the Probe‐augmented Class Distillation shows a greater distance from the core knowledge region than other strategies on the Prostate dataset, highlighting its capacity to expand the knowledge boundary. Bottleneck‐layer features are extracted from the segmentation network and projected into a 2D space via PCA. Knowledge distributions are then presented across four feature scales, from low‐level (a) to high‐level (d). The five knowledge extraction strategies compared are: (1) original data; (2) random noise; (3) noise‐injected data (a combination of noise and original data); (4) augmented data (using traditional techniques such as flipping and rotation); and (5) our knowledge probe.
	}
	\label{ablation_fig}
\end{figure*}

\subsection{Qualitative Analysis}
\subsubsection{Visualization of segmentation results}

\textbf{Continual Segmentation Process in the Prostate Dataset.}  
Fig.~\ref{continual_results} illustrates the evolution of catastrophic forgetting on the initial domain (RUNMC) during the continual segmentation process for the Prostate dataset. Overall, TKRL consistently shows the strongest resilience against forgetting compared to other methods. At Step 1 (training on the first domain), all methods achieve a high Dice Similarity Coefficient (DSC) of approximately 88.7\%, as identical training configurations are applied on RUNMC. By Step 2, a slight performance drop is observed for all methods. At Step 3, most approaches exhibit more pronounced degradation—manifested as under-segmentation—while TKRL remains relatively stable. Although a further decline occurs at Step 4, TKRL still achieves a DSC of 91.7\%. At Step 5, distillation-based baselines (e.g., KD and MiB) deteriorate further, yet TKRL maintains a higher DSC of 84.9\%. Finally, by Step 6, despite an overall dip due to increased segmentation complexity, TKRL exhibits the least deterioration. These observations confirm the robust ability of TKRL to retain previously learned knowledge while integrating new domains.

\textbf{Final-Domain Segmentation in Hippocampus and Polyp.}  
Fig.~\ref{final} presents the segmentation results for the Hippocampus and Polyp datasets after training on their respective final domains. In both tasks, TKRL demonstrates superior anti-forgetting performance relative to alternative methods. For the Hippocampus dataset, although Domain 2 exhibits strong similarities with Domain 3 resulting in relatively good performance across methods, Domain 1 remains challenging due to a prominent "hole" in the hippocampus. TKRL segments this region more completely than other approaches, highlighting improved retention capabilities. In the Polyp dataset, the first domain yields similar outcomes across methods. In Domain 2, isolated false positives appear in all cases, but these errors can be mitigated through simple post-processing. In Domain 3, despite a drop in overall segmentation accuracy, TKRL produces false-positive regions that are clearly separated from the correct segmentation, thereby facilitating efficient post-processing. In contrast, certain baselines (e.g., MAS) produce false positives that merge with correctly segmented regions, complicating or preventing successful post-processing.

\subsubsection{Visualization of Knowledge Gaps by Feature Distribution}
Fig.~\ref{ablation_fig} depicts the distribution of the old model’s knowledge under different data strategies, demonstrating that the proposed PCD (knowledge probes) extends the boundary farthest from the "core" knowledge region and uncovers more hidden knowledge. Bottleneck-layer features are extracted from a pretrained segmentation network and projected onto a 2D plane via Principal Component Analysis (PCA). The Prostate segmentation dataset is employed to analyze the extracted old knowledge distribution on the first domain during continual training on the second domain. Five data strategies are compared across four feature scales: original data, random noise, noise injection (noise added to image data), traditional data augmentation (e.g., flipping, rotation), and our knowledge probes (optimized random noise). At the lowest feature scale (Scale 1), knowledge probes and plain noise exhibit similar dispersion, suggesting that both methods activate basic features. However, at higher feature scales (Scales 2 and 3), our knowledge probes produce clearly larger and more directed boundary expansions. By Scale 4, the optimized probes become notably more clustered and directional, indicating that the gradient-based optimization actively targets underrepresented feature regions. In contrast, plain noise remains scattered and is less effective in guiding the extraction of latent knowledge from the old domain. Overall, the visualization confirms that the proposed method systematically pushes beyond the model’s conventional feature space, thereby enriching the new model with additional old knowledge.

\begin{figure}[!t]
	\centering
	\includegraphics[width=\linewidth]{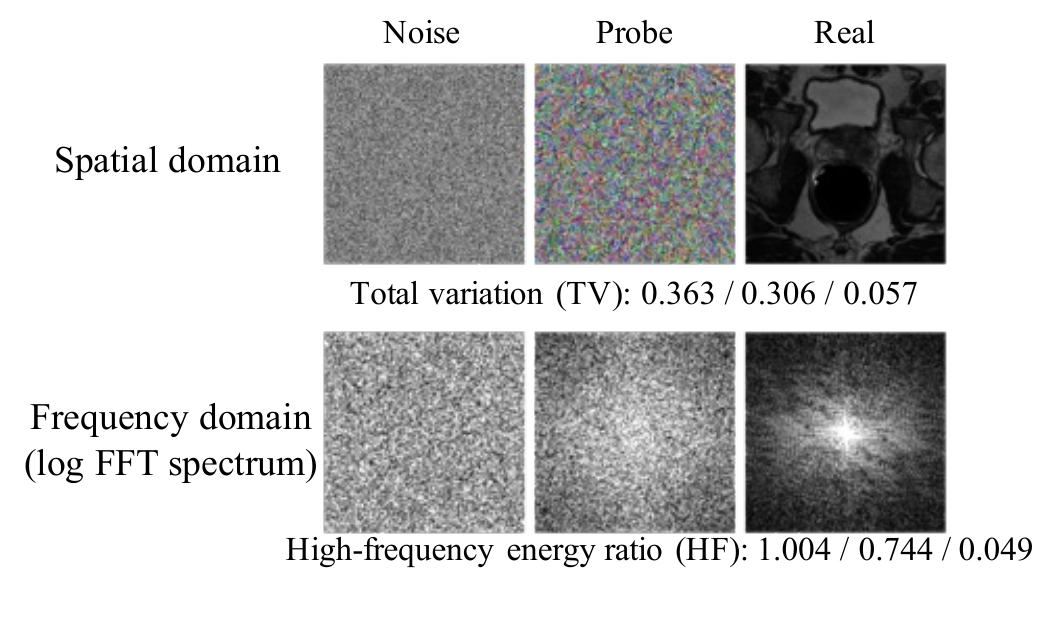}
	\caption{
		Probe-level analysis shows that probes are structured boundary-directed queries rather than adversarial high-frequency artifacts. It compares a random-noise sample, an optimized PCD probe, and a real image in both spatial and frequency domains. Consistent trends across roughness metrics (TV and HF) show a clear ordering from noise to probe to real images, where lower values indicate smoother and less high-frequency-dominated patterns.
	}
	\label{probe}
\end{figure}

\begin{figure}[h]
	\centering
	\includegraphics[width=\linewidth]{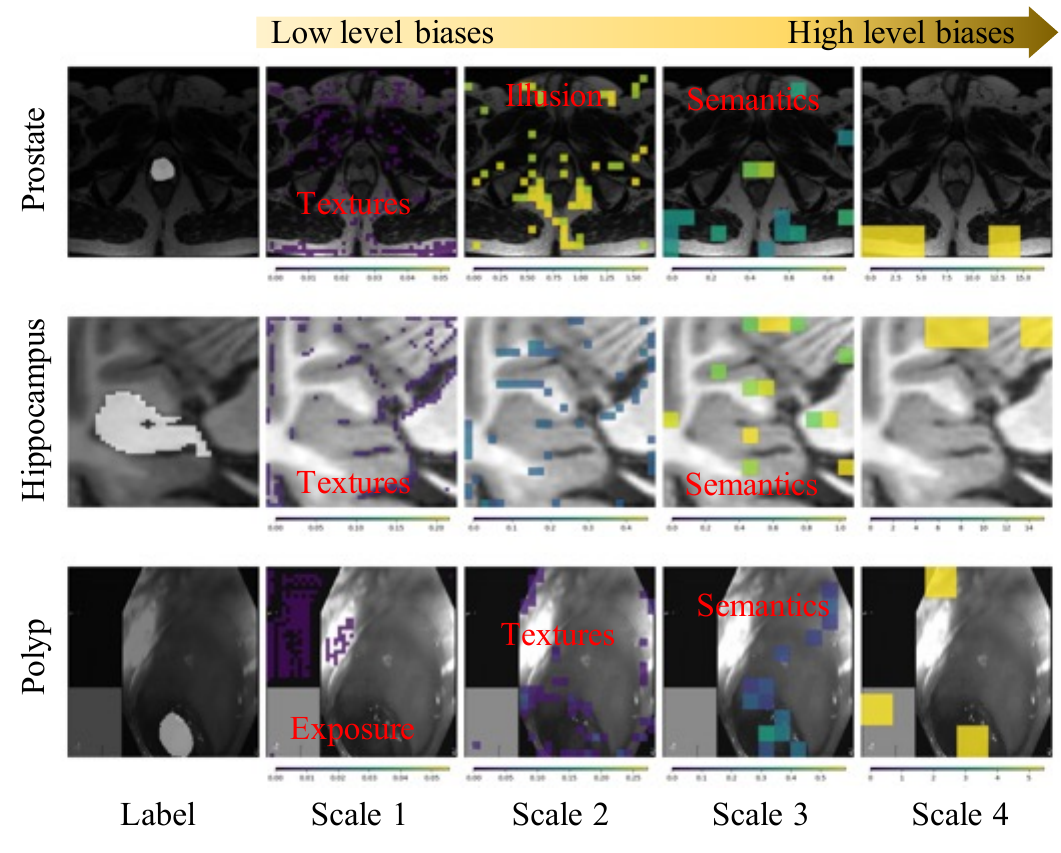}
	\caption{
		Visualization of the top 10\% high-uncertainty patches across four scales demonstrates that the Variance-guided Masked Autoencoder has the ability to capture potential knowledge biases. At lower scales, the method accurately detects edge regions prone to biases; at higher scales, it captures semantic information, highlighting its robustness in addressing knowledge biases.
	}
	\label{biases}
\end{figure}

\subsubsection{Probe-Level Analysis of PCD}
As shown in Fig.~\ref{probe}, the probe-level analysis demonstrates that gradient-generated probes in PCD are not intended to resemble anatomically realistic images, nor are they dominated by adversarial high-frequency noise. The probes are analyzed using total variation (TV) and high-frequency (HF) energy ratio, where higher values indicate stronger local oscillations and greater dominance of high-frequency components. Visually, the optimized probe exhibits reduced high-frequency dominance in the Fourier spectrum compared to random noise, while remaining distinct from natural image statistics. Quantitatively, the probe consistently lies between noise and real images on both metrics (TV = 0.363 / 0.306 / 0.057 and HF ratio = 1.004 / 0.744 / 0.049 for Noise / Probe / Real), indicating a structured but non-adversarial representation. These observations support the interpretation that PCD probes act as boundary-directed queries that expose under-covered regions of the teacher model’s decision space.

\subsubsection{Visualization of Knowledge Bias by Multi-Level Masks}
Fig.~\ref{biases} provides a visual representation of high-uncertainty patches that are selectively masked by VMA, demonstrating its capability to detect and correct potential biases across multiple feature scales. This hierarchical capture underscores the versatility of VMA in isolating different types of biases at various feature levels, ultimately contributing to more accurate knowledge correction. Specifically, for the Prostate dataset, Scale 1 predominantly detects biases related to textural edges; Scale 2 captures artifact-like illusions; and Scale 3 targets semantically meaningful structures, while Scale 4 reflects more abstract biases that are sometimes beyond direct human interpretation. In the Hippocampus dataset, Scales 1 and 2 primarily capture lower-level texture biases—an expected finding given the necessity for global context—while Scale 3 begins to reveal semantic biases in hippocampal boundaries, with Scale 4 remaining more abstract and challenging to describe in plain language. For the Polyp dataset, which exhibits high variability in shape, color, and location, a distinct bias pattern is observed: Scale 1 detects brightness or exposure disparities, Scale 2 addresses textural aspects, and Scales 3 and 4 progressively correct semantic biases of the polyp and the gastrointestinal tract. Overall, these multi-level visualizations validate VMA’s targeted approach to bias correction by effectively identifying and addressing both local textural and broader semantic errors inherited from the old model.

\section{Conclusions}
The proposed Targeted Knowledge Rectification Learning (TKRL) framework offers a novel distillation-based approach to address teacher-originated defects in domain continual medical image segmentation. By probing and correcting both knowledge gaps and biases overlooked by conventional distillation-based methods, TKRL substantially mitigates catastrophic forgetting. First, the Probe-augmented Class Distillation (PCD) module leverages gradient ascent to directly and quantitatively probe the old model's decision boundaries. This approach effectively recovers underrepresented knowledge that traditional data augmentation techniques fail to capture, thereby bridging knowledge gaps. Second, the Variance-guided Masked Autoencoder (VMA) module incorporates a multi-level uncertainty framework combined with learnable mask tokens. By dynamically detecting and reconstructing high-uncertainty regions, the method corrects biases propagated from the old model and adapts its reconstruction process to capture both local and global semantic structures. These innovations provide a robust solution for mitigating teacher-originated defects and enhancing the performance of domain continual segmentation. Consequently, TKRL presents a promising strategy for continuously evolving medical image segmentation systems that must retain accuracy on previously learned domains while effectively integrating new knowledge.

\bibliographystyle{IEEEtran}
\bibliography{references}   

@article{zhu2024boosting,
	title={Boosting knowledge diversity, accuracy, and stability via tri-enhanced distillation for domain continual medical image segmentation},
	author={Zhu, Zhanshi and Ma, Xinghua and Wang, Wei and Dong, Suyu and Wang, Kuanquan and Wu, Lianming and Luo, Gongning and Wang, Guohua and Li, Shuo},
	journal={Medical Image Analysis},
	volume={94},
	pages={103112},
	year={2024},
}

@article{gonzalez2020wrong,
	title={What is Wrong with Continual Learning in Medical Image Segmentation?},
	author={Gonzalez, Camila and Sakas, Georgios and Mukhopadhyay, Anirban},
	journal={arXiv preprint arXiv:2010.11008},
	year={2020}
}

@article{perkonigg2021dynamic,
	title={Dynamic memory to alleviate catastrophic forgetting in continual learning with medical imaging},
	author={Perkonigg, Matthias and Hofmanninger, Johannes and Herold, Christian J and Brink, James A and Pianykh, Oleg and Prosch, Helmut and Langs, Georg},
	journal={Nature communications},
	volume={12},
	number={1},
	pages={5678},
	year={2021},
}

@article{li2017learning,
	title={Learning without forgetting},
	author={Li, Zhizhong and Hoiem, Derek},
	journal={IEEE transactions on pattern analysis and machine intelligence},
	volume={40},
	number={12},
	pages={2935--2947},
	year={2017},
}

@article{hinton2015distilling,
	title={Distilling the knowledge in a neural network},
	author={Hinton, Geoffrey and Vinyals, Oriol and Dean, Jeff},
	journal={arXiv preprint arXiv:1503.02531},
	year={2015}
}

@article{shamshad2023transformers,
	title={Transformers in medical imaging: A survey},
	author={Shamshad, Fahad and Khan, Salman and Zamir, Syed Waqas and Khan, Muhammad Haris and Hayat, Munawar and Khan, Fahad Shahbaz and Fu, Huazhu},
	journal={Medical Image Analysis},
	volume={88},
	pages={102802},
	year={2023},
	publisher={Elsevier}
}

@article{mall2023comprehensive,
	title={A comprehensive review of deep neural networks for medical image processing: Recent developments and future opportunities},
	author={Mall, Pawan Kumar and Singh, Pradeep Kumar and Srivastav, Swapnita and Narayan, Vipul and Paprzycki, Marcin and Jaworska, Tatiana and Ganzha, Maria},
	journal={Healthcare Analytics},
	pages={100216},
	year={2023},
}

@article{li2023curriculum,
	title={Curriculum label distribution learning for imbalanced medical image segmentation},
	author={Li, Xiangyu and Luo, Gongning and Wang, Wei and Wang, Kuanquan and Li, Shuo},
	journal={Medical Image Analysis},
	volume={89},
	pages={102911},
	year={2023},
}

@article{garcea2023data,
	title={Data augmentation for medical imaging: A systematic literature review},
	author={Garcea, Fabio and Serra, Alessio and Lamberti, Fabrizio and Morra, Lia},
	journal={Computers in Biology and Medicine},
	volume={152},
	pages={106391},
	year={2023},
	publisher={Elsevier}
}

@inproceedings{he2022masked,
	title={Masked autoencoders are scalable vision learners},
	author={He, Kaiming and Chen, Xinlei and Xie, Saining and Li, Yanghao and Doll{\'a}r, Piotr and Girshick, Ross},
	booktitle={Proceedings of the IEEE/CVF conference on computer vision and pattern recognition},
	pages={16000--16009},
	year={2022}
}

@inproceedings{douillard2021plop,
	title={Plop: Learning without forgetting for continual semantic segmentation},
	author={Douillard, Arthur and Chen, Yifu and Dapogny, Arnaud and Cord, Matthieu},
	booktitle={Proceedings of the IEEE/CVF Conference on Computer Vision and Pattern Recognition},
	pages={4040--4050},
	year={2021}
}

@article{gonzalez2023lifelong,
	title={Lifelong nnU-Net: a framework for standardized medical continual learning},
	author={Gonz{\'a}lez, Camila and Ranem, Amin and Pinto dos Santos, Daniel and Othman, Ahmed and Mukhopadhyay, Anirban},
	journal={Scientific Reports},
	volume={13},
	number={1},
	pages={9381},
	year={2023},
	publisher={Nature Publishing Group UK London}
}

@article{wang2024comprehensive,
	title={A comprehensive survey of continual learning: theory, method and application},
	author={Wang, Liyuan and Zhang, Xingxing and Su, Hang and Zhu, Jun},
	journal={IEEE Transactions on Pattern Analysis and Machine Intelligence},
	year={2024},
	
}

@article{li2022domain,
	title={Domain-incremental cardiac image segmentation with style-oriented replay and domain-sensitive feature whitening},
	author={Li, Kang and Yu, Lequan and Heng, Pheng-Ann},
	journal={IEEE Transactions on Medical Imaging},
	volume={42},
	number={3},
	pages={570--581},
	year={2022},
	
}

@article{zhang2023s,
	title={S3R: Shape and Semantics-Based Selective Regularization for Explainable Continual Segmentation Across Multiple Sites},
	author={Zhang, Jingyang and Gu, Ran and Xue, Peng and Liu, Mianxin and Zheng, Hao and Zheng, Yefeng and Ma, Lei and Wang, Guotai and Gu, Lixu},
	journal={IEEE Transactions on Medical Imaging},
	volume={42},
	number={9},
	pages={2539--2551},
	year={2023},
	
}

@article{li2024dual,
	title={A dual enrichment synergistic strategy to handle data heterogeneity for domain incremental cardiac segmentation},
	author={Li, Kang and Zhu, Yu and Yu, Lequan and Heng, Pheng-Ann},
	journal={IEEE Transactions on Medical Imaging},
	volume={43},
	number={6},
	pages={2279--2290},
	year={2024},
}

@inproceedings{Bay_BiasPruner_MICCAI2024,
	title={Biaspruner: Debiased continual learning for medical image classification},
	author={Bayasi, Nourhan and Fayyad, Jamil and Bissoto, Alceu and Hamarneh, Ghassan and Garbi, Rafeef},
	booktitle={International Conference on Medical Image Computing and Computer-Assisted Intervention},
	pages={90--101},
	year={2024},
}

@inproceedings{Che_LowRank_MICCAI2024,
	title={Low-Rank Mixture-of-Experts for Continual Medical Image Segmentation},
	author={Chen, Qian and Zhu, Lei and He, Hangzhou and Zhang, Xinliang and Zeng, Shuang and Ren, Qiushi and Lu, Yanye},
	booktitle={International Conference on Medical Image Computing and Computer-Assisted Intervention},
	pages={382--392},
	year={2024},
}

@article{yang2022uncertainty,
	title={Uncertainty-aware contrastive distillation for incremental semantic segmentation},
	author={Yang, Guanglei and Fini, Enrico and Xu, Dan and Rota, Paolo and Ding, Mingli and Nabi, Moin and Alameda-Pineda, Xavier and Ricci, Elisa},
	journal={IEEE Transactions on Pattern Analysis and Machine Intelligence},
	volume={45},
	number={2},
	pages={2567--2581},
	year={2022},
	
}

@inproceedings{memmel2021adversarial,
	title={Adversarial Continual Learning for Multi-domain Hippocampal Segmentation},
	author={Memmel, Marius and Gonzalez, Camila and Mukhopadhyay, Anirban},
	booktitle={MICCAI Workshop on Domain Adaptation and Representation Transfer},
	pages={35--45},
	year={2021}
}

@article{ouyang2022causality,
	title={Causality-inspired single-source domain generalization for medical image segmentation},
	author={Ouyang, Cheng and Chen, Chen and Li, Surui and Li, Zeju and Qin, Chen and Bai, Wenjia and Rueckert, Daniel},
	journal={IEEE Transactions on Medical Imaging},
	volume={42},
	number={4},
	pages={1095--1106},
	year={2022},
	
}

@inproceedings{su2023rethinking,
	title={Rethinking data augmentation for single-source domain generalization in medical image segmentation},
	author={Su, Zixian and Yao, Kai and Yang, Xi and Huang, Kaizhu and Wang, Qiufeng and Sun, Jie},
	booktitle={Proceedings of the AAAI Conference on Artificial Intelligence},
	volume={37},
	number={2},
	pages={2366--2374},
	year={2023}
}

@inproceedings{zhou2023self,
	title={Self pre-training with masked autoencoders for medical image classification and segmentation},
	author={Zhou, Lei and Liu, Huidong and Bae, Joseph and He, Junjun and Samaras, Dimitris and Prasanna, Prateek},
	booktitle={2023 IEEE 20th International Symposium on Biomedical Imaging (ISBI)},
	pages={1--6},
	year={2023},
	organization={IEEE}
}

@inproceedings{wang2023swinmm,
	title={Swinmm: masked multi-view with swin transformers for 3d medical image segmentation},
	author={Wang, Yiqing and Li, Zihan and Mei, Jieru and Wei, Zihao and Liu, Li and Wang, Chen and Sang, Shengtian and Yuille, Alan L and Xie, Cihang and Zhou, Yuyin},
	booktitle={International Conference on Medical Image Computing and Computer-Assisted Intervention},
	pages={486--496},
	year={2023},
	
}

@article{dai2023swin,
	title={Swin MAE: masked autoencoders for small datasets},
	author={Dai, Yin and Liu, Fayu and Chen, Weibing and Liu, Yue and Shi, Lifu and Liu, Sheng and Zhou, Yuhang and others},
	journal={Computers in biology and medicine},
	volume={161},
	pages={107037},
	year={2023},
	publisher={Elsevier}
}

@inproceedings{zhai2023masked,
	title={Masked autoencoders are efficient class incremental learners},
	author={Zhai, Jiang-Tian and Liu, Xialei and Bagdanov, Andrew D and Li, Ke and Cheng, Ming-Ming},
	booktitle={Proceedings of the IEEE/CVF International Conference on Computer Vision},
	pages={19104--19113},
	year={2023}
}

@inproceedings{liu2024continual,
	title={Continual-MAE: Adaptive Distribution Masked Autoencoders for Continual Test-Time Adaptation},
	author={Liu, Jiaming and Xu, Ran and Yang, Senqiao and Zhang, Renrui and Zhang, Qizhe and Chen, Zehui and Guo, Yandong and Zhang, Shanghang},
	booktitle={Proceedings of the IEEE/CVF Conference on Computer Vision and Pattern Recognition},
	pages={28653--28663},
	year={2024}
}

@article{zhu2021class,
	title={Class-incremental learning via dual augmentation},
	author={Zhu, Fei and Cheng, Zhen and Zhang, Xu-Yao and Liu, Cheng-lin},
	journal={Advances in Neural Information Processing Systems},
	volume={34},
	pages={14306--14318},
	year={2021}
}

@ARTICLE{li2024continual,
	author={Li, Songze and Su, Tonghua and Zhang, Xu-Yao and Wang, Zhongjie},
	journal={IEEE Transactions on Neural Networks and Learning Systems}, 
	title={Continual Learning With Knowledge Distillation: A Survey}, 
	year={2024},
	volume={},
	number={},
	pages={1-21},
	doi={10.1109/TNNLS.2024.3476068}}

@ARTICLE{zuo2024hierarchical,
	author={Zuo, Yukun and Yao, Hantao and Zhuang, Liansheng and Xu, Changsheng},
	journal={IEEE Transactions on Pattern Analysis and Machine Intelligence}, 
	title={Hierarchical Augmentation and Distillation for Class Incremental Audio-Visual Video Recognition}, 
	year={2024},
	volume={46},
	number={11},
	pages={7348-7362},
}

@article{xie2021segformer,
	title={SegFormer: Simple and efficient design for semantic segmentation with transformers},
	author={Xie, Enze and Wang, Wenhai and Yu, Zhiding and Anandkumar, Anima and Alvarez, Jose M and Luo, Ping},
	journal={Advances in neural information processing systems},
	volume={34},
	pages={12077--12090},
	year={2021}
}

@inproceedings{tian2022multi,
	title={Multi-scale Multi-task Distillation for Incremental 3D Medical Image Segmentation},
	author={Tian, Mu and Yang, Qinzhu and Gao, Yi},
	booktitle={European Conference on Computer Vision},
	pages={369--384},
	year={2022},
	
}

@article{ali2023multi,
	title={A multi-centre polyp detection and segmentation dataset for generalisability assessment},
	author={Ali, Sharib and Jha, Debesh and Ghatwary, Noha and Realdon, Stefano and Cannizzaro, Renato and Salem, Osama E and Lamarque, Dominique and Daul, Christian and Riegler, Michael A and Anonsen, Kim V and others},
	journal={Scientific Data},
	volume={10},
	number={1},
	pages={75},
	year={2023},
	publisher={Nature Publishing Group UK London}
}

@inproceedings{liu2020shape,
	title={Shape-Aware Meta-learning for Generalizing Prostate MRI Segmentation to Unseen Domains},
	author={Liu, Quande and Dou, Qi and Heng, Pheng-Ann},
	booktitle={International Conference on Medical Image Computing and Computer-Assisted Intervention},
	pages={475--485},
	year={2020}
}

@article{kirkpatrick2017overcoming,
	title={Overcoming catastrophic forgetting in neural networks},
	author={Kirkpatrick, James and Pascanu, Razvan and Rabinowitz, Neil and Veness, Joel and Desjardins, Guillaume and Rusu, Andrei A and Milan, Kieran and Quan, John and Ramalho, Tiago and Grabska-Barwinska, Agnieszka and others},
	journal={Proceedings of the national academy of sciences},
	volume={114},
	number={13},
	pages={3521--3526},
	year={2017},
	publisher={National Acad Sciences}
}

@inproceedings{aljundi2018memory,
	title={Memory aware synapses: Learning what (not) to forget},
	author={Aljundi, Rahaf and Babiloni, Francesca and Elhoseiny, Mohamed and Rohrbach, Marcus and Tuytelaars, Tinne},
	booktitle={Proceedings of the European conference on computer vision (ECCV)},
	pages={139--154},
	year={2018}
}

@inproceedings{cermelli2020modeling,
	title={Modeling the background for incremental learning in semantic segmentation},
	author={Cermelli, Fabio and Mancini, Massimiliano and Bulo, Samuel Rota and Ricci, Elisa and Caputo, Barbara},
	booktitle={Proceedings of the IEEE/CVF Conference on Computer Vision and Pattern Recognition},
	pages={9233--9242},
	year={2020}
}

\appendix
\label{appendix}

To further evaluate the generality of TKRL, we conducted experiments on the Cardiac dataset originally used in TED \cite{zhu2024boosting}, which includes three anatomical structures: the left ventricular endocardium (LV-endo), the left ventricular epicardium (LV-epi), and the right ventricle (RV). 
As summarized in Table~\ref{tab:cardiac}, TKRL performs comparably to existing distillation-based approaches but shows limited advantage in this setting. 
Specifically, TKRL achieves average Dice scores of 90.88\%, 79.87\%, and 79.78\% for LV-endo, LV-epi, and RV, respectively, which are close to those of TED (91.95\%, 80.32\%, and 82.93\%). 
The backward transfer (BWT) values remain within a similar range, indicating that the continual learning process is not significantly improved by the proposed method. 

These observations are consistent with our theoretical formulation of Teacher-Originated Defects (TOD). 
The Cardiac dataset exhibits weak domain shift—most samples are collected under consistent scanning protocols—and the segmentation targets (ventricles and myocardium) have strong contrast and well-defined boundaries. 
Consequently, teacher-originated gaps and biases are minimal, and the TOD assumption is not strongly manifested. 
Under such conditions, modules designed to rectify teacher-originated knowledge defects (PCD and VMA) provide limited additional benefit. 
We regard this as a \textit{representative failure case}: it highlights that TKRL is particularly effective for tasks characterized by strong multi-center domain shifts (e.g., prostate, hippocampus, and polyp datasets), but less advantageous when domain differences are inherently small and teacher models contain few transferable defects. 
This finding underscores the importance of matching dataset characteristics with the underlying assumptions of the TOD framework when evaluating continual learning methods.

\begin{table}[h]
	\centering
	\caption{
		Results on the Cardiac dataset for three structures, where TKRL shows limited advantage due to weak domain shift and clear anatomical boundaries. AVG denotes average performance, and BWT indicates forgetting. \textbf{Bold} and \underline{underline} indicate the best and second-best results, respectively.
	}
	\label{tab:cardiac}
	\setlength{\tabcolsep}{5pt}
	\renewcommand{\arraystretch}{1.05}
	\scriptsize
	\begin{tabular}{l|cc|cc|cc}
		\hline
		\multirow{2}{*}{\textbf{Method}} & 
		\multicolumn{2}{c|}{\textbf{LV-endo}} & 
		\multicolumn{2}{c|}{\textbf{LV-epi}} & 
		\multicolumn{2}{c}{\textbf{RV}} \\
		\cline{2-7}
	& {AVG} & {BWT} & {AVG } & {BWT} & {AVG} & {BWT} \\
	\hline
	SEQ & 86.64 & -7.77 & 79.06 & -6.46 & 81.57 & -4.68 \\
	MAS & 90.65 & -2.94 & 79.33 & -5.82 & 82.53 & -4.16 \\
	EWC & 90.39 & -3.35 & 79.29 & \underline{-5.81} & 82.91 & -3.51 \\
	KD & 91.62 & -2.05 & 78.94 & -6.86 & 81.71 & -4.73 \\
	MiB & 91.59 & -1.98 & 79.41 & -5.94 & 81.69 & -4.79 \\
	PLOP & 91.65 & -2.00 & 79.58 & -5.66 & 81.56 & -4.93 \\
	TED & \textbf{91.95} & \textbf{-1.43} & \textbf{80.32} & \textbf{-5.35} & \underline{82.93} & \textbf{-3.30} \\
	\hline
	KD + PCD & 91.18 & -2.56 & 77.32 & -8.67 & 81.79 & \underline{-3.50} \\
	KD + VMA & \underline{91.78} & \underline{-1.76} & 78.39 & -6.79 & \textbf{83.22} & -3.92 \\
	TKRL & 90.88 & -2.68 & \underline{79.87} & -5.92 & 79.78 & -5.39 \\
		\hline
	\end{tabular}
\end{table}

\end{document}